\documentclass[10pt,twocolumn,letterpaper]{article}
\usepackage[T1]{fontenc}
\usepackage[pagenumbers]{cvpr}
\usepackage{marvosym}
\usepackage{microtype}
\usepackage{multirow}
\usepackage{array}
\usepackage{tabularx}
\usepackage{mathtools}
\usepackage{enumitem}
\usepackage{subcaption}
\definecolor{cvprblue}{rgb}{0.21,0.49,0.74}
\usepackage[pagebackref,breaklinks,colorlinks,allcolors=cvprblue]{hyperref}
\usepackage[capitalize,nameinlink,noabbrev]{cleveref}
\definecolor{draftpurple}{HTML}{7B3294}
\definecolor{volteal}{HTML}{2A9D8F}
\definecolor{volpurple}{HTML}{7057D9}
\newcommand{\cbest}[1]{\begingroup\setlength{\fboxsep}{0.9pt}\colorbox{volteal!26}{\strut\textbf{#1}}\endgroup}
\newcommand{\csec}[1]{\begingroup\setlength{\fboxsep}{0.9pt}\colorbox{volteal!13}{\strut #1}\endgroup}
\newcommand{\ctrd}[1]{\begingroup\setlength{\fboxsep}{0.9pt}\colorbox{volteal!6}{\strut #1}\endgroup}
\newcommand{\method}{VoxWAM}
\newcommand{\R}{\mathbb{R}}
\newcommand{\E}{\mathbb{E}}

\DeclareMathOperator{\IoU}{IoU}
\DeclareMathOperator{\sigmoid}{sigmoid}
\setlist[itemize]{leftmargin=*,nosep}
\graphicspath{{figures/}}

\newif\ifextendedresults
\extendedresultstrue
\title{VoxWAM: 4D Semantic Occupancy Fields for World-Action Manipulation from Multi-View RGB}
\author{Tianyi Yan\textsuperscript{1,2}, Zijun Wang\textsuperscript{2}, Dubing Chen\textsuperscript{1}, Jiasen Zheng\textsuperscript{3}, Xingtai Gui\textsuperscript{1}, Huan Zheng\textsuperscript{1}, \\Siyu Ren\textsuperscript{2,\,\ensuremath{\dagger}}, FengJiao Chen\textsuperscript{2}, Xuezhi Cao\textsuperscript{2}, Cheng-zhong Xu\textsuperscript{1}, Jianbing Shen\textsuperscript{1,\Letter}
\\[3pt]
\textsuperscript{1} University of Macau\qquad \textsuperscript{2} Meituan\qquad \textsuperscript{3} Northwestern University
}

\date{}
\hypersetup{pdftitle={VoxWAM: 4D Semantic Occupancy Fields for World-Action Manipulation from Multi-View RGB},pdfauthor={},pdfsubject={Research preprint}}
\makeatletter
\apptocmd{\@maketitle}{\vspace*{-10pt}
\begin{minipage}{\textwidth}
\captionsetup{type=figure,skip=4pt}
\centering
\includegraphics[width=\textwidth]{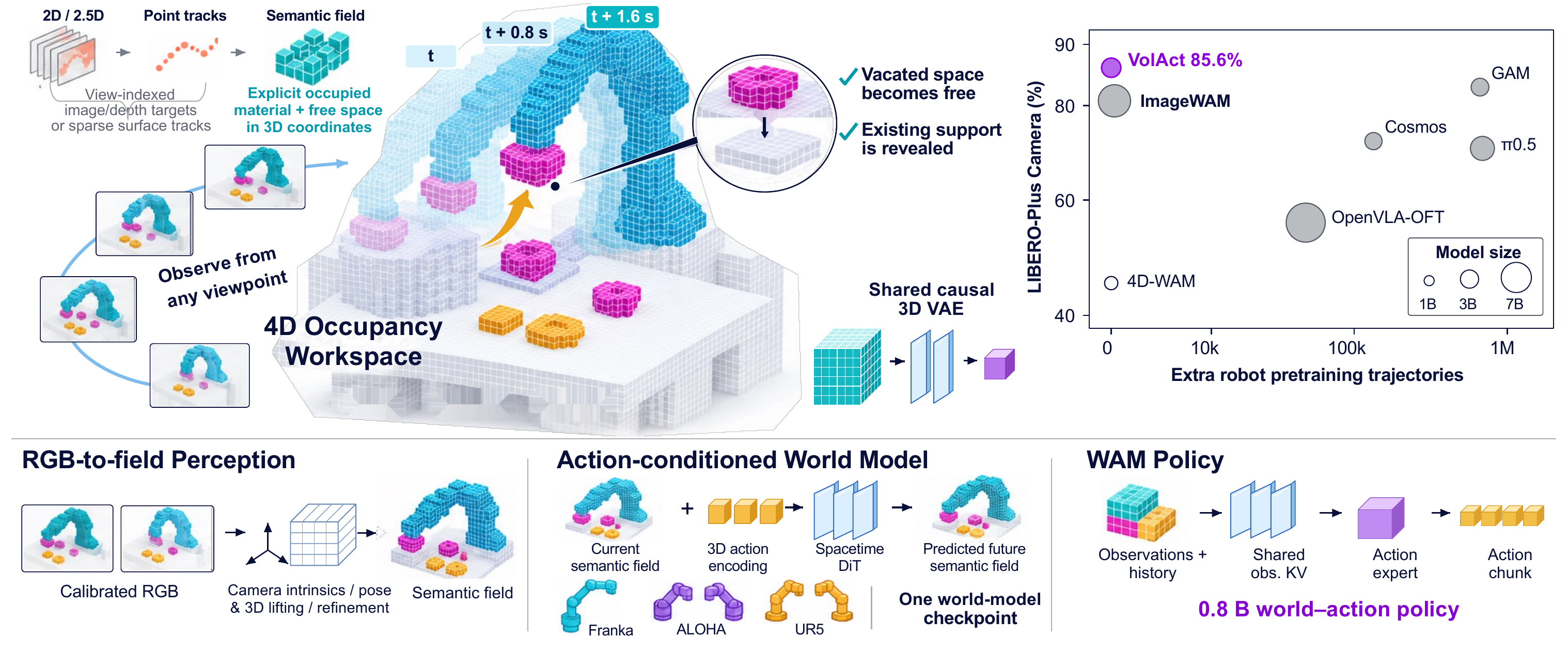}
\caption{\textbf{\method{}: native 4D semantic occupancy fields for manipulation.}
A shared causal 3D Occupancy VAE connects calibrated RGB-to-field perception, robot-conditioned 4D world modeling, and direct action generation. Operating purely from calibrated multi-view RGB, \method{} reaches \textbf{85.6\%} on LIBERO-Plus Camera Viewpoints with a compact \textbf{0.8B} world--action policy ($0.2\text{B}$ 4D DiT core; bubble area denotes policy parameters) without large-scale external robot corpora or web-video backbones.}
\label{fig:teaser}
\end{minipage}
}{}{}
\makeatother
\begin{document}
\maketitle
\begingroup
\renewcommand{\thefootnote}{}
\footnotetext{%
  \ensuremath{\dagger}\ Project lead.\quad
  \Letter\ Corresponding author.%
}
\endgroup
\begin{abstract}
World-Action Models (WAMs) ground robotic manipulation in anticipating how candidate motions reshape physical workspace states.
However, view-indexed video and depth predictors expend multi-billion-parameter backbones on photometric appearance or tie geometric density to camera frustums, whereas Lagrangian 3D surface-point trajectories define no state variable at fixed workspace coordinates, leaving vacated free-space clearance and newly exposed occluded structures unsupervised.
We present \method{}, a 3D-native world--action framework operating purely from calibrated multi-view RGB, language, and proprioception without hardware depth sensors.
\method{} represents the workspace on a view-invariant $2\,\text{cm}$ metric 3D semantic occupancy field under dual Eulerian state-transition and Lagrangian 3D-displacement supervision, unifying three components:
(i)~calibrated RGB-to-field perception combining depth-guided volumetric lifting, multi-scale volumetric enhancement, and shared 2D/3D prototype supervision;
(ii)~an action-conditioned 4D world model (\emph{\method{}-WM}) built on a time-preserving causal \emph{3D Occupancy VAE}, conditioning a 4D spatiotemporal DiT uniformly on swept 3D robot volumes to simulate contact dynamics across diverse trained robot morphologies without kinematic retargeting; and
(iii)~a compact occupancy-native world--action policy ($0.8\text{B}$ policy; $0.2\text{B}$ 4D DiT core) that couples hierarchical 3D field and perception features with the pretrained world trunk via causal-isolated pre-RoPE memory routing for single-prefill, future-decoding-free control.
Trained without web-video generative backbones or large-scale external robot corpora, \method{} achieves $98.65\%$ on standard LIBERO, $82.51\%$ across all $10{,}030$ LIBERO-Plus out-of-distribution scenarios ($85.62\%$ on Camera Viewpoints), and $92.8\%$/$92.3\%$ on clean/randomized RoboTwin~2.0 purely from calibrated multi-view RGB, while reaching up to $93.23\%$ multi-domain ($95.68\%$ LIBERO) post-VAE semantic IoU in 3D perception and $70.7\%$--$75.2\%$ specialized ($63.1\%$--$69.7\%$ unified) dynamic new-position F1 ($2.83$--$5.15\,\text{cm}$ 3D displacement EPE) in 4D world simulation.
\end{abstract}

\section{Introduction}
\label{sec:introduction}

Robotic manipulation physically rearranges three-dimensional matter in space over time~\cite{peract,dp3}.
Unlike passive visual recognition or collision-free navigation, manipulative control makes and breaks contact to displace objects, articulate enclosures, and reconfigure a shared 3D workspace~\cite{dsr,doughnet}.
While reactive visuomotor policies map current observations directly to actions~\cite{diffusionpolicy,openvla,pi0,pi05}, recent World-Action Models (WAMs) advance control by coupling action generation with predicting how candidate motions reshape future scene states~\cite{videovla,cosmospolicy,fastwam,pointwam}.
Yet because physical contact unfolds in 3D space while visual observations arrive as 2D projections~\cite{spatialvla,robo3r}, designing a WAM hinges on a fundamental representational question: \emph{how should current 3D workspace states and their 4D temporal evolution be indexed and supervised for contact-rich manipulation?}

Current efforts answer this question along three main lines, each facing an intrinsic structural bottleneck in how space and dynamics are parameterized.
First, \emph{view-indexed and rendering-supervised models} forecast 2D videos~\cite{videovla,fastwam,fasterwam,cosmospolicy,lingbotva}, camera-ray 2.5D depth and pointmaps~\cite{tesseract,rynnworld,gap,flexpi,prismwam,depthworld}, or view-rendered dynamic 3D Gaussians~\cite{manigaussian,manigaussianpp,gaf}.
Video WAMs expend multi-billion-parameter backbones on synthesizing photometric texture and lighting alongside dynamics, and even robot-frame pointmaps~\cite{depthworld} or Gaussian splats~\cite{gaf} tie spatial density and supervision to camera frustums or heuristic registration rather than a unified volumetric state.
Second, \emph{Lagrangian 3D point-trajectory models}~\cite{pointworld,pointwam} track 3D displacements of initially visible surface points; however, defining no state variable at fixed workspace coordinates leaves vacated free space and newly exposed interiors unsupervised, while relying on rollout planning~\cite{pointworld} or learned hand-to-robot retargeting~\cite{pointwam}.
Third, \emph{static 3D policies and coarse occupancy models} fall short of unified 4D manipulation control: single-frame 3D and spatial policies~\cite{peract,dp3,robouniview,fetchbot,gam,unitas} omit explicit 4D world simulation, volumetric planners~\cite{dsr,doughnet} require costly sampling, and driving occupancy models~\cite{occworld,occwam}, action-free predictors~\cite{robooccworld}, or occupancy-guided video generators~\cite{orv} lack fine-grained, multi-embodiment contact simulation coupled with a direct action expert.

Consider what contact-rich tasks---extracting an item wedged in clutter, seating an object inside a vessel, sliding open a drawer, or coordinating two arms (Fig.~\ref{fig:teaser})---physically demand across fixed 3D coordinates.
Reliable control hinges on anticipating three workspace transitions: (i)~\emph{semantic target arrival}, identifying which metric locations become occupied by target categories; (ii)~\emph{free-space clearance}, ensuring vacated cells return to empty space without ghost residue that obstructs transit or closure; and (iii)~\emph{structural revelation}, exposing occluded surfaces and cavities as obstacles shift.
Capturing these fixed-coordinate (\emph{Eulerian}) state transitions while preserving directional (\emph{Lagrangian}) material transport calls for supervising discrete volumetric occupancy jointly with continuous 3D displacement---and because contact acts through swept 3D robot geometry rather than morphology-specific joint vectors, conditioning on 3D robot volumes naturally unifies heterogeneous embodiments.
These principles motivate a \emph{3D-native WAM formulation} bridged end-to-end from calibrated RGB cameras to closed-loop control.

We introduce \textbf{\method{}}, an occupancy-native framework that represents the workspace on a fixed metric 3D semantic occupancy lattice and models its 4D evolution under dual Eulerian--Lagrangian supervision (Fig.~\ref{fig:overview}).
Operating solely from calibrated multi-view RGB without hardware depth sensors, our \emph{calibrated RGB-to-field perception frontend} combines depth-guided volumetric lifting from a frozen monocular metric prior~\cite{da3} with multi-scale volumetric enhancement and shared 2D/3D category prototypes, reconstructing fine semantic occupancy fields and dense volumetric features that preserve thin geometry and small occluded targets.
Within the time-preserving latent space of a causal \textbf{3D Occupancy VAE}, our \emph{action-conditioned 4D world model} (\textbf{\method{}-WM}) employs a 4D spatiotemporal DiT to jointly predict fixed-coordinate semantic occupancy residual flow~\cite{rectifiedflow} and source-anchored 3D material displacement.
Conditioning transitions uniformly on swept 3D robot-occupancy volumes allows a single \method{}-WM model to simulate contact-induced arrival, clearance, and object semantics across single-arm, bimanual, and multiple trained robot morphologies without kinematic retargeting.

To translate 4D physical foresight into low-latency control, our \emph{occupancy-native world--action policy} initializes from both the pretrained world trunk and its multimodal geometric context pathway, fusing encoded 3D fields, pooled sub-voxel perception features, 3D-grounded vision--language tokens~\cite{florence2,umt5}, and executed history in a single clean observation prefill.
During training, an asymmetric memory firewall co-supervises the shared trunk with 4D world dynamics without future leakage while routing observation-only \emph{pre-RoPE} keys and values to a lightweight embodiment-masked action expert, preventing history-extrapolation shortcuts and rotary phase mismatch between 4D spatial latents and temporal action queries.
At deployment, both future world simulation and 3D volume decoding are bypassed for single-prefill iterative action denoising, enabling a compact $0.8\text{B}$ policy ($0.2\text{B}$ 4D DiT core) trained without web-scale video generative backbones or large-scale external robot corpora.

Our main contributions are summarized as follows:
\begin{itemize}
    \item We propose \method{}, a 3D-native world--action modeling framework that formulates manipulation learning on a view-invariant metric 3D semantic occupancy field under dual Eulerian state-transition and Lagrangian 3D-displacement supervision across perception, world simulation, and control.
    \item We design a depth-sensor-free calibrated RGB-to-field perception frontend combining depth-guided volumetric lifting, multi-scale volumetric enhancement, and instance-balanced 2D/3D prototype alignment to reconstruct fine semantic occupancy fields and dense volumetric features.
    \item We introduce \method{}-WM, an action-conditioned 4D world model built on a time-preserving causal 3D Occupancy VAE that conditions a 4D spatiotemporal DiT uniformly on swept 3D robot volumes to simulate contact dynamics across diverse robot morphologies without kinematic retargeting.
    \item We develop a compact occupancy-native world--action policy that couples hierarchical 3D field and perception features with the pretrained world trunk and world-context pathway via causal-isolated pre-RoPE memory routing for future-decoding-free closed-loop control.
\end{itemize}

With a compact \textbf{0.8B} world--action policy ($0.2\text{B}$ 4D DiT core; $1.28\text{B}$ full resident RGB stack) trained without web-video generative backbones or large-scale external robot corpora, \method{} achieves \textbf{98.65\%} on standard LIBERO, \textbf{82.51\%} across all $10{,}030$ \textbf{LIBERO-Plus}~\cite{liberoplus} OOD scenarios (\textbf{85.62\%} on Camera Viewpoints), and \textbf{92.8\%}/\textbf{92.3\%} on clean/randomized \textbf{RoboTwin~2.0}~\cite{robotwin} purely from calibrated multi-view RGB.
Our RGB-to-field frontend reconstructs $2\,\text{cm}$ semantic occupancy at \textbf{92.85\%}/\textbf{93.23\%} multi-domain direct/post-VAE semantic IoU ($95.68\%$ post-VAE on LIBERO).
Conditioned on swept 3D robot volumes, \method{}-WM reaches \textbf{70.65\%--75.17\%} specialized (\textbf{63.14\%--69.69\%} unified) dynamic new-position F1 (up to \textbf{+24.5\,pp} over unconditioned 4D flow) and \textbf{2.83--5.15\,cm} 3D displacement EPE across RoboTwin, LIBERO, and five trained morphologies.

\section{Related Work}
\label{sec:related}

\paragraph{RGB-based policy learning and world-action models.}
Visuomotor policies map 2D images to actions via conditional denoising~\cite{diffusionpolicy} or pretrained vision-language-action (VLA) backbones~\cite{openvla,pi0,pi05,xvla}.
Video and image world-action models also forecast future visual frames~\cite{videovla,cosmospolicy,lingbotva,imagewam}, and Fast-WAM~\cite{fastwam} and Faster-WAM~\cite{fasterwam} show that visual co-training improves control representations without test-time frame decoding.
Because pixel-indexed targets couple physical dynamics with camera perspective and photometric appearance, these models rely on multi-billion-parameter video backbones.
\method{} keeps single-prefill, future-decoding-free control, replacing pixel synthesis with workspace-indexed 4D semantic occupancy transitions and physical 3D displacement in a compact generative core.

\paragraph{3D spatial policies and point-trajectory world models.}
Spatial policies incorporate 3D geometry via RGB-D voxels~\cite{peract}, point clouds~\cite{dp3}, 3D-grounded spatial/VLA features~\cite{spatialvla,threedvla,gam,unitas}, or feed-forward RGB reconstruction~\cite{robo3r}. Geometric 3D/4D world-action models predict pixel-indexed depth, pointmaps, or dense 3D correspondence~\cite{tesseract,rynnworld,depthworld,gap,flexpi,prismwam,wam4d,four_d_wam}, or view-rendered dynamic 3D Gaussians~\cite{manigaussian,manigaussianpp,gaf}.
In explicit 3D space, PointWorld~\cite{pointworld} forecasts point-cloud scene flow for sampling-based planning, and PointWAM~\cite{pointwam} predicts 3D trajectories of scene and hand points with semantic point features by pretraining on human hand videos and retargeting forecast hand motions to robot commands.
\method{} differs in three respects: (i)~Lagrangian point transport defines no state variable at fixed workspace coordinates, leaving vacated free-space clearance and newly exposed occluded structures without state supervision, whereas \method{} pairs a location-indexed 4D multi-label semantic field with source-anchored 3D displacement; (ii)~rather than requiring depth-sensed point clouds, \method{} lifts calibrated multi-view RGB via monocular depth priors without hardware depth cameras; and (iii)~instead of rollout planning~\cite{pointworld} or hand-trajectory retargeting~\cite{pointwam}, \method{} conditions dynamics uniformly on 3D robot-occupancy volumes across single- and dual-arm morphologies and predicts actions through a KV-shared expert.

\paragraph{Occupancy perception and generative world modeling.}
Occupancy representations support static manipulation perception~\cite{robouniview,fetchbot} and volumetric planning~\cite{dsr,doughnet}; RoboOccWorld~\cite{robooccworld} forecasts action-free robotic semantic occupancy, and ORV~\cite{orv} conditions robot video synthesis on 4D occupancy.
In autonomous driving, OccWorld, OccSora, and OccLLaMA~\cite{occworld,occsora,occllama} generate 4D occupancy with ego-motion or language tokens, and OccWAM~\cite{occwam} pairs future occupancy with continuous planar ego-trajectories via flow matching.
Compared with static dual-RGB occupancy in FetchBot~\cite{fetchbot} and coarse driving grids in OccWAM, \method{} combines multi-scale calibrated RGB-to-field perception, morphology-unified robot-volume-conditioned 4D semantic simulation, and future-decoding-free manipulation control on a $2\,\text{cm}$ workspace lattice.

\section{Methodology}
\label{sec:method}

\begin{figure*}[t]
\centering
\includegraphics[width=\textwidth]{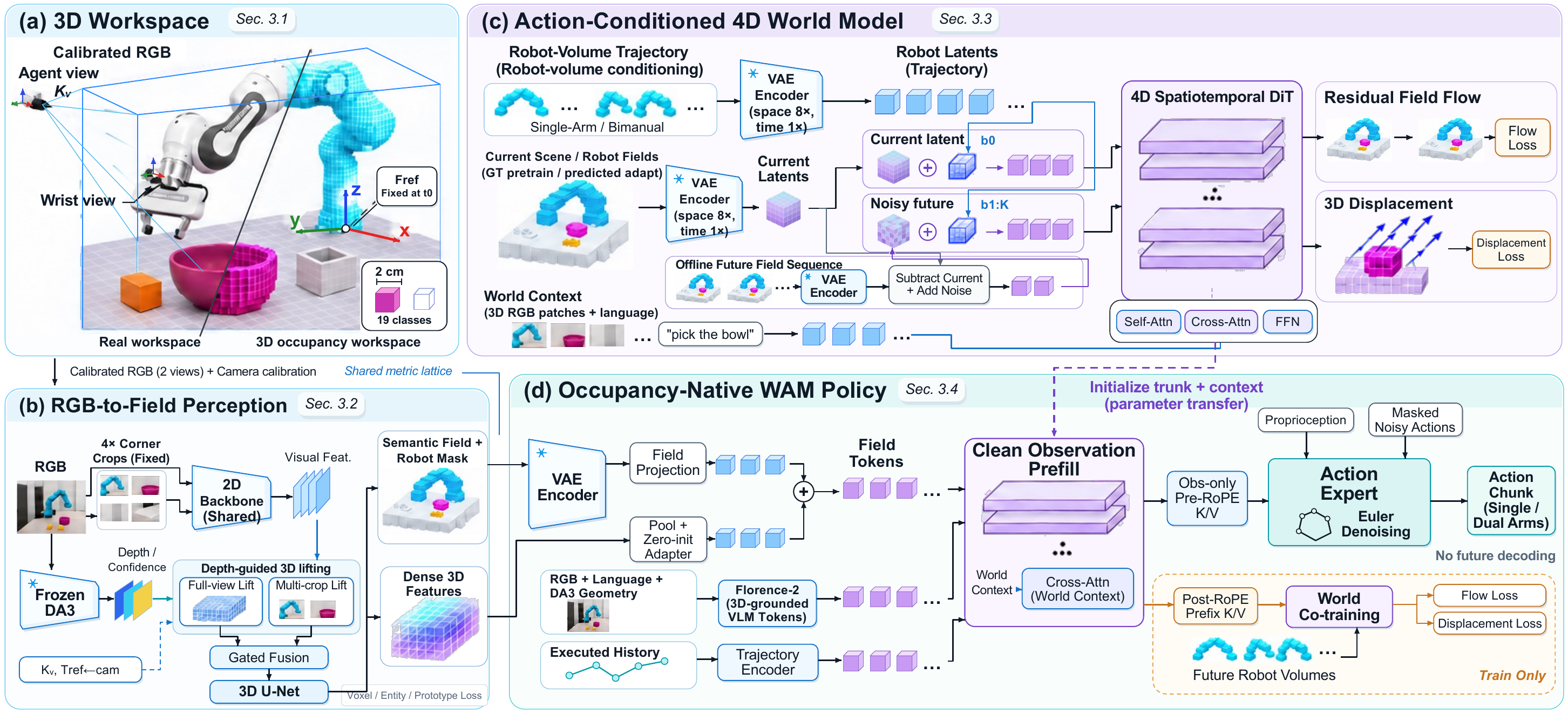}
\caption{\textbf{Overview of \method{}.}
\textbf{(a)~3D Workspace} anchors calibrated views in an episode-fixed metric robot frame $\mathcal{F}_{\mathrm{ref}}$ discretized into a $2\,\text{cm}$, $19$-class 3D semantic occupancy lattice.
\textbf{(b)~RGB-to-Field Perception} applies depth-guided lifting and multi-scale volumetric enhancement to reconstruct $2\,\text{cm}$ semantic fields and dense 3D features.
\textbf{(c)~Action-Conditioned 4D World Model (\method{}-WM)} maps 4D fields into a causal \textbf{3D Occupancy VAE} latent space and trains a morphology-unified 4D DiT under dual Eulerian--Lagrangian supervision.
\textbf{(d)~Occupancy-Native WAM Policy} couples hierarchical 3D-semantic observations in a clean prefill and routes causal-isolated pre-RoPE memory to an embodiment-masked action expert without future volume decoding.}
\label{fig:overview}
\end{figure*}

\method{} grounds manipulation world--action learning in a location-indexed metric 3D semantic occupancy field from synchronized calibrated multi-view RGB images, language, and proprioception (Fig.~\ref{fig:overview}).
We first formalize our 3D-native framework (Sec.~\ref{sec:semantic_field}), followed by calibrated RGB-to-field perception (Sec.~\ref{sec:rgb_to_field}), our action-conditioned 4D world model \textbf{\method{}-WM} (Sec.~\ref{sec:field_dynamics}), and our occupancy-native world--action policy (Sec.~\ref{sec:field_policy}).

\subsection{3D-Native World--Action Formulation}
\label{sec:semantic_field}

\paragraph{View-invariant field representation.}
Given multi-view RGB $\mathcal{I}_t = \{I_{t,v}\}_{v=1}^{N_v}$, instruction $\ell$, and proprioception $q_t$, conventional video WAMs~\cite{videovla,cosmospolicy,fastwam,fasterwam,lingbotva} optimize an action chunk $a_{1:H}$ alongside pixel-indexed future frames $V_{1:K} = (I_{t+\tau_1},\dots,I_{t+\tau_K})$:
\begin{equation}
    \mathcal{L}_{\mathrm{vid\text{-}WAM}} = \mathcal{L}_{\mathrm{act}}(a_{1:H}) + \lambda\,\mathcal{L}_{\mathrm{vid}}(V_{1:K} \mid \mathcal{I}_t, \ell).
    \label{eq:vid_wam}
\end{equation}
Supervising camera pixels entangles contact physics with perspective frustums and appearance, leaves fixed 3D coordinates unsupervised for free-space clearance and occluded interiors, and binds conditioning to single-robot kinematics.
To decouple workspace dynamics from camera views without depth sensors or privileged test-time state, \method{} operates in an episode-fixed metric frame $\mathcal{F}_{\mathrm{ref}}$ discretized into a $2\,\text{cm}$ lattice $\mathcal{G}$ (see supplement).
At step $t$, it receives only the non-privileged observation $\mathcal{O}_t = (\mathcal{I}_t, \mathcal{K}_t, \ell, q_t, \mathcal{H}_t)$, with calibrated intrinsics and poses $\mathcal{K}_t = \{K_v, T_{\mathrm{ref}\leftarrow\mathrm{cam},t,v}\}_{v=1}^{N_v}$ and executed gripper trajectory $\mathcal{H}_t$.
The workspace state on $\mathcal{G}$ is a multi-label semantic occupancy field:
\begin{equation}
    O_t : \mathcal{G} \rightarrow \{0,1\}^{C}, \qquad C = 19,
    \label{eq:semantic_field}
\end{equation}
spanning background, robot body ($c_{\mathrm{rob}}$), and $15$ object classes ($C_{\mathrm{obj}}$), where $0^C$ denotes free space.
Retaining channel $c_{\mathrm{rob}}$ (zero-padded in $\{0,1\}^C$ to share encoders) defines the aligned robot volume $B_t$, while each future horizon $t+\tau_k$ ($k=1,\dots,K$) is paired with source-anchored 3D displacement $f_k(p) = p_{t+\tau_k} - p_t \in \R^3$ in $\mathcal{F}_{\mathrm{ref}}$.

\paragraph{Unified world--action factorization.}
To connect visual sensing with 4D physical foresight and low-latency control, we factorize learning on $\mathcal{G}$ as
\begin{equation*}
\begin{aligned}
    \text{Perception:}\;\; & (\widehat{O}_t, \widehat{B}_t, F_t^{\mathrm{vol}}) = F_\theta(\mathcal{I}_t, \mathcal{K}_t), \\
    \text{4D World:}\;\; & p_\phi\big(O_{t+\tau_{1:K}}, f_{1:K} \mid \widetilde{O}_t, \widetilde{B}_t, \mathcal{O}_t, B_{t+\tau_{1:K}}\big), \\
    \text{WAM Policy:}\;\; & p_\omega\big(a_{1:H} \mid \widehat{O}_t, \widehat{B}_t, F_t^{\mathrm{vol}}, \mathcal{O}_t\big),
\end{aligned}
\end{equation*}
where ground-truth $(O_{t+\tau_{0:K}}, B_{t+\tau_{0:K}}, f_{1:K})$ provide offline supervision, with $(\widetilde{O}_t, \widetilde{B}_t) = (O_t, B_t)$ during world pretraining and $(\widehat{O}_t, \widehat{B}_t)$ during visual-bridge co-adaptation, so closed-loop control $p_\omega$ executes solely from $\mathcal{O}_t$.

\subsection{Calibrated RGB-to-Field Perception}
\label{sec:rgb_to_field}

\paragraph{Depth-guided volumetric lifting.}
Lifting RGB rays without depth sensors causes severe frustum smearing behind surfaces.
We pair a multi-scale 2D backbone $\Psi_{2\mathrm{D}}$ with a frozen Depth Anything~3 (DA3)~\cite{da3} prior predicting metric depth $\widehat{D}_{t,v}$ and confidence $\alpha_{t,v}$, mapping pixel $\widetilde{u} = (u,v,1)^\top$ into $\mathcal{F}_{\mathrm{ref}}$ via
\begin{equation}
    \begin{bmatrix} p_{t,v}(u,v) \\ 1 \end{bmatrix}
    = T_{\mathrm{ref}\leftarrow\mathrm{cam},t,v}
      \begin{bmatrix} \widehat{D}_{t,v}(u,v)\,K_v^{-1}\widetilde{u} \\ 1 \end{bmatrix}.
    \label{eq:backprojection}
\end{equation}
Conversely, projecting coarse lattice centers $p \in \mathcal{G}_{\mathrm{coarse}}$ onto view $v$ yields pixel coordinates $\pi_v(p)$ and ray depth $z_v(p)$; aggregating view features with depth-consistency weights $w_{t,v}(p) = g\big(|z_v(p) - \widehat{D}_{t,v}(\pi_v(p))|, \alpha_{t,v}(\pi_v(p))\big)$ constructs a smear-free base volume $V_{\mathrm{base}}(p)$ via a lifting operator $\Gamma$:
\begin{equation*}
    V_{\mathrm{base}} = \Gamma\big(\{\Psi_{2\mathrm{D}}(I_{t,v}), K_v, T_{\mathrm{ref}\leftarrow\mathrm{cam},t,v}, w_{t,v}\}_{v=1}^{N_v}\big).
\end{equation*}

\paragraph{Multi-scale volumetric enhancement.}
Small targets and thin rims span only a few pixels in full views, yet external 2D detectors fail under clutter.
Given $M$ deterministic overlapping sub-crops $\{\mathcal{R}_m(I_{t,v})\}_{m=1}^M$ with analytically rescaled intrinsics $K_{v,m} = S_m K_v$ (see supplement), we lift shared-backbone crop features under the same depth weights $w_{t,v}$ into a high-frequency local volume $V_{\mathrm{enh}} = \Gamma(\{\Psi_{2\mathrm{D}}(\mathcal{R}_m(I_{t,v})), K_{v,m}, T_{\mathrm{ref}\leftarrow\mathrm{cam},t,v}, w_{t,v}\}_{v,m})$ with coverage mask $\kappa \in \{0,1\}^{\mathcal{G}_{\mathrm{coarse}}}$, and fuse it via gated residual injection:
\begin{equation}
    V_{\mathrm{fused}} = V_{\mathrm{base}} + \kappa \odot \sigmoid(G_{\mathrm{gate}}) \odot G_{\mathrm{res}}(V_{\mathrm{base}}, V_{\mathrm{enh}}, \kappa).
    \label{eq:vol_enhance}
\end{equation}
A 3D U-Net refines $V_{\mathrm{fused}}$ onto $\mathcal{G}$ into dense features $F_t^{\mathrm{vol}}$ and class probabilities $\widehat{P}_t(p,c) = \sigmoid(\ell_\theta(p,c))$, recovering fine occluded geometry ($\widehat{O}_t = \mathbb{I}[\widehat{P}_t \ge 0.5]$) alongside sub-voxel features for policy grounding.

\paragraph{Instance-balanced prototype supervision.}
Because empty space and support surfaces dominate $\mathcal{G}$, uniform voxel losses under-supervise small entities and cause local overfill.
Defining union occupancy $p_{\cup}(p) = 1 - \prod_{c=1}^{C}(1 - \widehat{P}_t(p,c))$ to supervise free space without a mutually exclusive empty class, we optimize $F_\theta$ via
\begin{equation}
    \mathcal{L}_{\mathrm{perc}}
    = \mathcal{L}_{\mathrm{vol}} + \lambda_{\mathrm{hn}}\mathcal{L}_{\mathrm{hn}} + \lambda_{\mathrm{ent}}\mathcal{L}_{\mathrm{ent}} + \lambda_{\mathrm{geom}}\mathcal{L}_{\mathrm{geom}} + \lambda_{\mathrm{proto}}\mathcal{L}_{\mathrm{proto}},
    \label{eq:perception_loss}
\end{equation}
combining global union focal/Dice, semantic BCE, and Lov\'asz-sigmoid losses ($\mathcal{L}_{\mathrm{vol}}$~\cite{lovasz}) with class-wise hard-negative mining ($\mathcal{L}_{\mathrm{hn}}$) and dilated entity-ROI hard-example losses ($\mathcal{L}_{\mathrm{ent}}, \mathcal{L}_{\mathrm{geom}}$).
During training, $\mathcal{L}_{\mathrm{proto}}$ aligns projected 2D visual and 3D $F_t^{\mathrm{vol}}$ features against shared category prototypes $\{u_c\}_{c=1}^{C}$ via cosine similarity, sharpening semantic boundaries at zero inference cost.

\subsection{Action-Conditioned 4D World Model}
\label{sec:field_dynamics}

\paragraph{Time-preserving causal latent space.}
Modeling multi-horizon flow directly on $\mathcal{G}$ is prohibitive, whereas temporal downsampling blurs contact timing.
A causal \textbf{3D Occupancy VAE} $(E_\psi, D_\psi)$ compresses $\mathcal{G}$ by $r=8$ per spatial axis onto $\widetilde{\mathcal{G}}$ while preserving $1\times$ frame-level temporal resolution via causal 3D convolutions.
Pretrained once with $\mathcal{L}_{\mathrm{VAE}} = \mathcal{L}_{\mathrm{vol}} + \lambda_{\mathrm{KL}}\mathcal{L}_{\mathrm{KL}}$ and frozen, its posterior-mean encoder $\overline{E}_\psi$ separates online single-frame from causal sequence encoding over $O_{0:K} = (O_t, O_{t+\tau_1}, \dots, O_{t+\tau_K})$:
\begin{equation}
    z_0 = \mathrm{Norm}\big(\overline{E}_\psi(O_0)_0\big), \quad
    z_k = \mathrm{Norm}\big(\overline{E}_\psi(O_{0:K})_k\big),
    \label{eq:vae}
\end{equation}
for $k=1,\dots,K$.
Applying $\overline{E}_\psi$ to robot volumes $(B_0, B_{0:K})$ yields $(b_0, b_{1:K})$ (and online $(\widehat{z}_0, \widehat{b}_0)$ from $(\widehat{O}_t, \widehat{B}_t)$; we write $(\widetilde{z}_0, \widetilde{b}_0)$ for current conditioning latents).

\paragraph{Morphology-unified volumetric conditioning.}
Conditioning transitions on joint vectors binds object physics to a single robot's kinematics.
In \textbf{\method{}-WM}, a 4D spatiotemporal DiT on $\widetilde{\mathcal{G}}$ injects projected robot-volume latents into aligned current and noisy future scene tokens:
\begin{equation*}
    \widetilde{h}_0 = \Phi_z(\widetilde{z}_0) + \Phi_{\mathrm{rob}}(\widetilde{b}_0), \quad
    \widetilde{h}_k(x_{s,k}) = \Phi_{\mathrm{fut}}(x_{s,k}) + \Phi_{\mathrm{rob}}(b_k),
\end{equation*}
while each block cross-attends to 3D-grounded multimodal context $\mathcal{C}_t^{\mathrm{world}}$ (UMT5 text~\cite{umt5} and RGB patches lifted via Eq.~\eqref{eq:backprojection}), unifying contact simulation across single-arm, bimanual, and heterogeneous morphologies without retargeting; during offline world training and evaluation, $B_{t+\tau_{1:K}}$ is supplied from recorded trajectories (or candidate FK rasterization when planning), whereas closed-loop policy rollout never requires future robot volumes.

\paragraph{Dual Eulerian--Lagrangian 4D dynamics.}
Eulerian occupancy lacks continuous motion gradients, whereas Lagrangian point tracks leave fixed coordinates unsupervised for clearance and revelation.
Defining residuals $\Delta_k = z_k - \widetilde{z}_0$ and linear interpolants $x_s = (1-s)\epsilon + s\Delta$ ($s \sim \mathcal{U}[0,1]$, $\epsilon \sim \mathcal{N}(0,I)$), we optimize spatial-validity-weighted ($w$) rectified flow~\cite{rectifiedflow} on $\widetilde{\mathcal{G}}$,
\begin{equation}
\begin{aligned}
    \mathcal{L}_{\mathrm{RF}} = \E_{s,\epsilon}\!\Bigg[\frac{1}{K}\sum_{k=1}^{K} \Big\|&v_{\phi,k}\big(x_s, s \mid \widetilde{z}_0, \widetilde{b}_0, b_{1:K}, \mathcal{C}_t^{\mathrm{world}}\big) \\[-3pt]
    &- (\Delta_k - \epsilon_k)\Big\|_{w}^{2}\Bigg],
\end{aligned}
\label{eq:world_rf}
\end{equation}
jointly with a readout head regressing mean 3D displacement $\overline{f}_k(v) \in \R^3$ of occupied source voxels within cell $v \in \widetilde{\mathcal{G}}$ via SmoothL1 loss $\mathcal{L}_{\mathrm{disp}}$:
\begin{equation}
    \mathcal{L}_{\mathrm{world}} = \mathcal{L}_{\mathrm{RF}} + \lambda_{\mathrm{disp}}\mathcal{L}_{\mathrm{disp}},
    \label{eq:world_loss}
\end{equation}
supervising fixed-coordinate state transitions alongside continuous 3D material transport.

\subsection{Occupancy-Native World--Action Policy}
\label{sec:field_policy}

\begin{table*}[t]
\centering
\scriptsize
\setlength{\tabcolsep}{1.0pt}
\caption{\textbf{Closed-loop manipulation success (\%).} \emph{Params} reports policy parameters; \emph{Ext.~Data} gives external robot/video pretraining scale beyond the target benchmark (gray rows denote heavily pretrained baselines). LIBERO averages four suites; RoboTwin~2.0 trains jointly on 50 clean + 500 randomized demos/task. External results follow their original papers; \method{} operates purely from calibrated RGB without depth sensors.}
\label{tab:benchmark_overview}
\begin{tabular*}{\textwidth}{@{\extracolsep{\fill}}lrcrrrrrrrrrrr@{}}
\toprule
\multirow{2}{*}{Method} & \multirow{2}{*}{\shortstack{Params\\(B)}} & \multirow{2}{*}{\shortstack{Ext.\ Data\\(Robot / Vid.)}} & LIBERO & \multicolumn{8}{c}{LIBERO-Plus} & \multicolumn{2}{c}{RoboTwin 2.0}\\
\cmidrule(lr){4-4}\cmidrule(lr){5-12}\cmidrule(lr){13-14}
 & & & Avg. & Camera & Robot & Lang. & Light & BG & Noise & Layout & Overall & Clean & Random\\
\midrule
\multicolumn{14}{@{}l}{\textit{VLA / spatial policies}}\\
OpenVLA~\cite{openvla}\textsuperscript{u} & 7.0 & 970k ep. & 76.5 & 0.8 & 3.5 & 23.0 & 8.1 & 34.8 & 15.2 & 28.5 & 15.6 & -- & --\\
OpenVLA-OFT~\cite{imagewam,flexpi} & 7.5 & 970k ep. & 97.1 & 56.4 & 31.9 & 79.5 & 88.7 & 93.3 & 75.8 & 74.2 & 69.6 & -- & --\\
SpatialVLA~\cite{spatialvla}\textsuperscript{u} & 3.5 & 1.1M ep. & 78.1 & -- & -- & -- & -- & -- & -- & -- & -- & -- & --\\
X-VLA~\cite{xvla}\textsuperscript{u} & 0.9 & 290k ep. & 98.1 & 23.4 & 89.7 & 75.7 & 88.2 & 96.0 & 62.7 & 71.8 & 71.4 & 72.9 & 72.8\\
$\pi_0$~\cite{pi0}\textsuperscript{u} & 3.0 & $>$10k hrs & 94.15 & 13.8 & 6.0 & 58.8 & 85.0 & 81.4 & 79.0 & 68.9 & 53.6 & 65.92 & 58.40\\
$\pi_{0.5}$~\cite{pi05}\textsuperscript{u} & 3.0 & $>$10k hrs & 96.9 & 75.4 & 77.5 & 85.6 & 96.9 & 94.6 & 89.7 & 85.7 & 85.7 & 82.74 & 76.76\\
GAM~\cite{gam} & 1.4 & 784k ep. & 97.6 & 83.1 & 70.0 & 84.8 & 97.2 & 94.3 & 95.3 & 79.1 & 85.5 & -- & --\\
\midrule
\multicolumn{14}{@{}l}{\textit{Video / image WAMs}}\\
Cosmos Policy~\cite{cosmospolicy}\textsuperscript{u} & 2.0 & $\sim$1M+ vid. & 98.5 & 75.8 & 63.3 & 81.7 & 96.5 & 88.9 & 92.7 & 82.2 & 82.2 & -- & --\\
LingBot-VA~\cite{lingbotva}\textsuperscript{u} & 5.3 & 16k hrs + vid. & 98.5 & 40.9 & 83.0 & 86.4 & 82.3 & 53.1 & 64.4 & 76.2 & 69.5 & 92.90 & 91.50\\
Fast-WAM~\cite{fastwam}\textsuperscript{u} & 6.0 & $\sim$1B+ vid. & 97.6 & 16.4 & 44.5 & 68.9 & 78.2 & 53.7 & 37.7 & 60.7 & 51.5 & 91.88 & 91.78\\
Faster-WAM~\cite{fasterwam} & 6.0 & $\sim$1B+ vid. & 99.0 & 53.8 & 71.6 & 94.7 & 96.3 & 61.3 & 63.6 & 79.1 & 73.6 & 92.78 & 92.26\\
\textcolor{gray}{ImageWAM (4B)~\cite{imagewam}} & \textcolor{gray}{4.5+} & \textcolor{gray}{web img.} & \textcolor{gray}{98.4} & \textcolor{gray}{80.8} & \textcolor{gray}{50.3} & \textcolor{gray}{91.4} & \textcolor{gray}{98.1} & \textcolor{gray}{85.5} & \textcolor{gray}{93.8} & \textcolor{gray}{80.5} & \textcolor{gray}{83.1} & \textcolor{gray}{93.20} & \textcolor{gray}{93.56}\\
\midrule
\multicolumn{14}{@{}l}{\textit{3D / 4D world-action models}}\\
WAM4D~\cite{wam4d} & 5.7+ & 16k hrs + vid. & -- & -- & -- & -- & -- & -- & -- & -- & -- & 93.8 & 89.9\\
4D-WAM~\cite{four_d_wam} & 6.0 & $\sim$1B+ vid. & 98.6 & 45.15 & 64.26 & 90.63 & 94.29 & 57.71 & 69.08 & 79.21 & 71.01 & 91.92 & 90.76\\
PrismWAM~\cite{prismwam} & 6.0 & 2.3k hrs + vid. & 99.35 & 60.60 & 67.61 & 92.13 & 99.65 & 99.54 & 67.46 & 81.70 & 79.44 & -- & --\\
\textcolor{gray}{Flex-$\pi$ (joint)~\cite{flexpi}} & \textcolor{gray}{6.0} & \textcolor{gray}{500 hrs + vid.} & \textcolor{gray}{98.5} & \textcolor{gray}{73.7} & \textcolor{gray}{53.1} & \textcolor{gray}{84.3} & \textcolor{gray}{91.9} & \textcolor{gray}{93.8} & \textcolor{gray}{93.4} & \textcolor{gray}{82.9} & \textcolor{gray}{80.9} & \textcolor{gray}{94.3} & \textcolor{gray}{94.8}\\
\textcolor{gray}{UNITAS~\cite{unitas}} & \textcolor{gray}{1.7} & \textcolor{gray}{9-src.\ ($\sim$100k+)} & \textcolor{gray}{99.8} & \textcolor{gray}{82.1} & \textcolor{gray}{94.2} & \textcolor{gray}{85.0} & \textcolor{gray}{98.1} & \textcolor{gray}{96.3} & \textcolor{gray}{84.5} & \textcolor{gray}{87.7} & \textcolor{gray}{89.1} & \textcolor{gray}{--} & \textcolor{gray}{--}\\
\midrule
\textbf{\method{} (RGB)} & \textbf{0.8} & \textbf{4.1k ep.\ (A+C)} & \textbf{98.65} & \textbf{85.62} & 70.19 & 79.64 & 92.73 & 79.65 & 91.57 & 79.54 & \textbf{82.51} & 92.8 & 92.3\\
\bottomrule
\end{tabular*}
\par\vspace{2pt}
\begin{minipage}{\textwidth}
\scriptsize
\textsuperscript{u}LIBERO / Plus values from UNITAS~\cite{unitas}; RoboTwin values from~\cite{imagewam,fasterwam,flexpi}. External overall scores follow source reporting (see supplement); ours is $8{,}276/10{,}030$ (Cam.\ $1{,}369/1{,}599$). ``--'' denotes unavailable settings; \method{} uses $0.8\text{B}$ policy ($1.28\text{B}$ with frozen perception/VAE) and $4{,}130$ A+C demos for perception/WM pretraining.
\end{minipage}
\end{table*}

\paragraph{Hierarchical 3D-semantic observation grounding.}
Transferring \method{}-WM into closed-loop control requires preserving its geometric conditioning while recovering sub-VAE $2\,\text{cm}$ contact detail and fine instruction semantics.
Initializing from the pretrained 4D DiT trunk and $\mathcal{C}_t^{\mathrm{world}}$ pathway, we construct a clean prefix $\mathcal{P}_t = [\mathcal{T}_{\mathrm{vlm}}, e_0 \;;\; \mathcal{T}_{\mathrm{hist}}]$ of $N_{\mathrm{obs}}$ observation and $N_{\mathrm{hist}}$ history tokens, pairing 3D-grounded Florence-2 tokens $\mathcal{T}_{\mathrm{vlm}}$~\cite{florence2} and encoded trajectory history $\mathcal{T}_{\mathrm{hist}}$ with hierarchical field tokens fused via zero-initialized projection $\Phi_{\mathrm{vol}}$:
\begin{equation}
    e_0 = \Phi_{\mathrm{field}}(\widehat{z}_0, \widehat{b}_0) + \Phi_{\mathrm{vol}}\big(\mathrm{Pool}(F_t^{\mathrm{vol}})\big).
    \label{eq:hier_field}
\end{equation}
Processing $\mathcal{P}_t$ in one noise-free pass with cross-attention to $\mathcal{C}_t^{\mathrm{world}}$ unites 4D physical priors with $2\,\text{cm}$ geometry without increasing sequence length.

\paragraph{Causal-isolated pre-RoPE memory routing.}
Co-training 4D dynamics with control risks future leakage, history-extrapolation shortcuts, and rotary mismatch between 4D spatial latents $(T,Z,Y,X)$ and 1D temporal actions.
Across $\mathcal{P}_t = (\text{Obs}, \text{Hist})$, training-only $\text{World}$, and action-expert $\text{Act}$ tokens, layer $l$ enforces asymmetric routing:
\begin{equation*}
\begin{aligned}
    \text{Prefill:}\;\; & (\text{Obs}, \text{Hist}) \leftrightarrow (\text{Obs}, \text{Hist}), \\
    \text{World (train):}\;\; & \text{World} \rightarrow \big(K_l^{\mathrm{post}}(\text{Obs}, \text{Hist}),\, V_l(\text{Obs}, \text{Hist})\big), \\
    \text{Expert:}\;\; & \text{Act} \rightarrow \big(W_l^K K_l^{\mathrm{pre}}(\text{Obs}),\, W_l^V V_l(\text{Obs})\big),
\end{aligned}
\end{equation*}
where width-$d_a$ ($d_a < d$) action queries attend over projected observation-only \emph{pre-RoPE} keys and values alongside state $q_t$ and noisy actions, folding history context into $\text{Obs}$ while preventing shortcuts and 4D rotary phase distortion.

\paragraph{Embodiment-masked direct action flow.}
To avoid multi-frame 3D decoding latency and separate embodiment heads, we unify single-arm and bimanual commands in $a = a_{1:H} \in \R^{H\times d_{\mathrm{act}}}$ gated by binary validity mask $m \in \{0,1\}^{H\times d_{\mathrm{act}}}$ (see supplement).
For $a_\gamma = m \odot ((1-\gamma)\eta + \gamma a)$ with $\gamma \sim \mathcal{U}[0,1]$ and $\eta \sim \mathcal{N}(0,I)$, action velocity network $u_\omega(a_\gamma, \gamma \mid \mathcal{P}_t, q_t)$ minimizes
\begin{equation}
    \mathcal{L}_{\mathrm{act}} = \E_{\gamma,\eta}\!\left[
        \frac{\big\|m \odot \big(u_\omega(a_\gamma, \gamma \mid \mathcal{P}_t, q_t) - (a - \eta)\big)\big\|_2^2}
             {\|m\|_1}
    \right].
    \label{eq:action_rf}
\end{equation}
Following perception and world pretraining, we co-adapt the policy end-to-end on $(\widehat{z}_0, \widehat{b}_0, F_t^{\mathrm{vol}})$ with centered world residuals $\Delta_k = z_k - \widehat{z}_0$ under
\begin{equation}
    \mathcal{L}_{\mathrm{WAM}} = \mathcal{L}_{\mathrm{act}} + \lambda_{\mathrm{world}}\mathcal{L}_{\mathrm{world}},
    \label{eq:joint_wam_loss}
\end{equation}
and bypass both the world branch and $D_\psi$ at deployment for single-prefill, $10$-step Euler control.
For full architectural widths, loss weights, and training details, see the supplement.

\section{Experiments}
\label{sec:experiments}

\paragraph{Setup.}
We pretrain the 3D Occupancy VAE, perception frontend, and \method{}-WM from scratch on $6{,}090$ trajectories ($2\,\text{cm}$, $19$-class lattices; supplement) across RoboTwin~2.0~\cite{robotwin} (\textbf{A}, $2{,}432$ clean demos, $50$ bimanual tasks), LIBERO~\cite{libero} (\textbf{B}, $1{,}960$ demos, $40$ single-arm tasks), and five-embodiment scenes (\textbf{C}, $1{,}698$ demos, $20$ tasks), without web-video generative backbones or large-scale external robot corpora.
Closed-loop policies are evaluated on standard LIBERO ($2{,}000$ trials), full \textbf{LIBERO-Plus}~\cite{liberoplus} ($10{,}030$ OOD scenarios; $1{,}506$ subset for ablations), and \textbf{RoboTwin~2.0} ($50$ clean + $500$ randomized demos/task, evaluated on Clean and Random splits).

\subsection{Closed-Loop Manipulation and OOD Robustness}
\label{sec:exp_policy}

Table~\ref{tab:benchmark_overview} compares \method{} against published VLAs, 2D video/image WAMs, and 3D/4D WAMs.
Operating purely from calibrated RGB without depth sensors, \textbf{\method{}~(RGB)} achieves \textbf{98.65\%} on standard LIBERO, \textbf{82.51\%} ($8{,}276/10{,}030$) across full LIBERO-Plus---setting the highest Camera Viewpoints score at \textbf{85.62\%} ($1{,}369/1{,}599$) alongside \textbf{92.73\%} Lighting and \textbf{91.57\%} Sensor Noise---and \textbf{92.8\%}/\textbf{92.3\%} on clean/randomized RoboTwin~2.0.
With a compact \textbf{0.8B} policy ($0.21\text{B}$ 4D DiT core, $\sim\!7\times$ smaller than $6\text{B}$ video WAMs) and no web-video backbones, \method{} surpasses larger video WAMs~\cite{fastwam,fasterwam,lingbotva,cosmospolicy} and 3D/4D WAMs~\cite{four_d_wam,prismwam,flexpi} on LIBERO-Plus while matching $5\text{B}$--$6\text{B}$ bimanual WAMs on RoboTwin~2.0, running in \textbf{184.0\,ms} P50 ($29.8\,\text{ms}$ action expert) on one RTX~5090~D (supplement).

\subsection{Calibrated RGB-to-Field Perception}
\label{sec:exp_perception}

\begin{table}[t]
\centering
\footnotesize
\setlength{\tabcolsep}{1.0pt}
\caption{\textbf{Calibrated RGB-to-field progression} on the same 96 held-out multi-domain frames (A/B/C, 32 each; \%, Sec.~\ref{sec:rgb_to_field}). Step counts and input resolutions increase across stages (10k low-res $\rightarrow$ 16.5k/22.5k HD), so rows reflect recipe progression rather than single-factor ablations.}
\label{tab:perception}
\begin{tabular}{@{}lrrrrrr@{}}
\toprule
Perception Stage (Ckpt.) & \shortstack{Sem.\\IoU$\uparrow$} & \shortstack{FP/\\GT$\downarrow$} & \shortstack{Small\\R$\uparrow$} & \shortstack{Targ.\\R$\uparrow$} & \shortstack{Zero\\$\downarrow$} & \shortstack{VAE\\IoU$\uparrow$}\\
\midrule
\textit{Oracle GT $\rightarrow$ Frozen VAE} & -- & \textit{0.63} & \textit{98.39} & -- & \textit{1} & \textit{98.86}\\
\midrule
Direct Latent Reg.\ (10k, LR) & -- & 6.96 & 81.45 & -- & 6 & 87.95\\
Depth-Guided 3D Lifting (10k, LR) & \ctrd{88.13} & \ctrd{9.09} & \ctrd{89.96} & -- & 3 & \ctrd{91.14}\\
+ Inst.-Balanced Sup.\ (16.5k, HD) & \csec{91.73} & \csec{4.57} & \cbest{93.00} & \csec{87.40} & \cbest{1} & \csec{92.28}\\
\textbf{+ Multi-Scale Vol.\ Enh.\ (22.5k)} & \cbest{92.85} & \cbest{3.84} & \csec{92.70} & \cbest{89.07} & \cbest{1} & \cbest{93.23}\\
\bottomrule
\end{tabular}
\end{table}

\begin{figure}[t]
\centering
\includegraphics[width=\columnwidth]{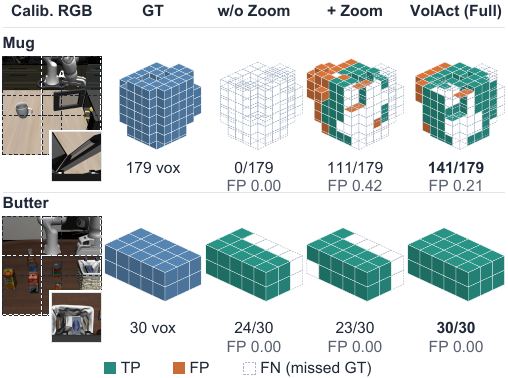}
\caption{\textbf{Post-VAE target recovery.} Multi-scale enhancement recovers an occluded mug, while prototype specialization suppresses false fill and restores all $30$ butter voxels.}
\label{fig:qual_perception}
\end{figure}

Table~\ref{tab:perception} and Fig.~\ref{fig:qual_perception} trace our perception frontend across $96$ held-out A/B/C frames ($32$ each).
Direct RGB-to-latent regression misses small objects ($6$ zero-hit entities), whereas explicit \emph{depth-guided 3D lifting} gains $+8.5\text{ pp}$ in small-entity recall.
Scaling to HD views with \emph{instance-balanced supervision} ($\mathcal{L}_{\mathrm{hn}}, \mathcal{L}_{\mathrm{ent}}$) halves false positives ($9.09\% \rightarrow 4.57\%$, $93.00\%$ small recall), and \emph{multi-scale volumetric enhancement} reaches \textbf{92.85\%} direct (\textbf{93.23\%} post-VAE) multi-domain IoU ($3.84\%$ FP/GT); adding prototype alignment ($\mathcal{L}_{\mathrm{proto}}$; supplement) on LIBERO further reaches \textbf{95.68\%} post-VAE IoU and $92.74\%$ target recall.

\subsection{Action-Conditioned 4D World Simulation}
\label{sec:exp_world}
\label{sec:exp_cross_embodiment}

\begin{figure*}[t]
\centering
\includegraphics[width=0.86\textwidth]{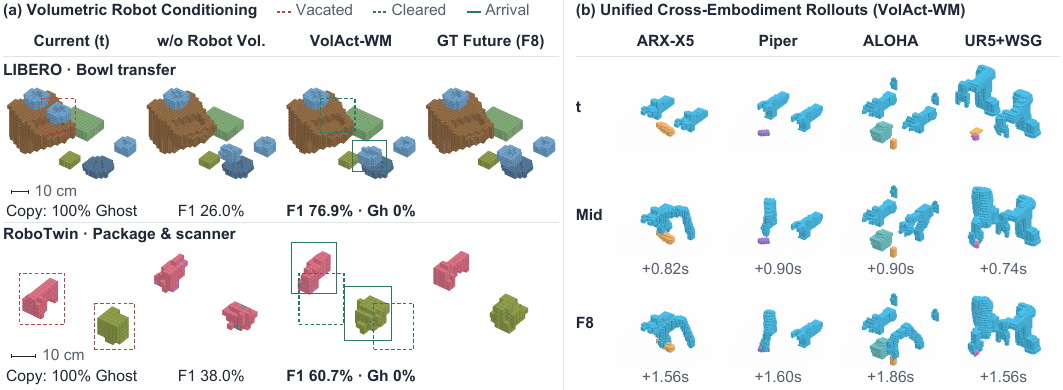}
\caption{\textbf{4D world simulation at horizon F8.} \textbf{(a)}~Given future robot volumes, \textbf{\method{}-WM} predicts target arrival and clears vacated space over static copy and action-free flow. \textbf{(b)}~One unified checkpoint simulates four morphologies on held-out C scenes without kinematic retargeting.}
\label{fig:qual_world}
\label{fig:cross_embodiment}
\end{figure*}

\begin{table}[t]
\centering
\footnotesize
\setlength{\tabcolsep}{0.85pt}
\caption{\textbf{Action-conditioned 4D world prediction} at final horizon F8 across RoboTwin (A), LIBERO (B), and five-embodiment scenes (C). Dynamic/semantic metrics (\%) and moving-object 3D displacement EPE (\emph{Disp.}, cm).}
\label{tab:world}
\begin{tabular}{@{}llrrrrrr@{}}
\toprule
\shortstack[l]{Dom.\\($n$)} & Variant & \shortstack{New\\F1$\uparrow$} & \shortstack{Obj.\\IoU$\uparrow$} & \shortstack{Ghost\\$\downarrow$} & \shortstack{Sem.\\IoU$\uparrow$} & \shortstack{Cls.\\F1$\uparrow$} & \shortstack{Disp.\\$\downarrow$}\\
\midrule
A & Copy Current & 0.00 & 88.60 & 100.0 & 88.11 & 78.56 & 9.73\\
(150) & w/o Robot Vol. & \ctrd{60.16} & \ctrd{93.94} & \ctrd{9.79} & \csec{92.68} & \csec{85.91} & --\\
 & \method{}-WM (Unif.) & \csec{69.69} & \csec{95.20} & \csec{6.34} & \cbest{94.16} & \cbest{88.71} & \csec{3.08}\\
 & \method{}-WM (Spec.) & \cbest{75.17} & \cbest{96.00} & \cbest{4.23} & -- & -- & \cbest{2.83}\\
\midrule
B & Copy Current & 0.00 & 93.72 & 100.0 & 93.51 & 87.03 & 17.80\\
(160) & w/o Robot Vol. & \ctrd{38.64} & \ctrd{95.06} & \ctrd{7.90} & \ctrd{94.81} & \ctrd{92.04} & --\\
 & \method{}-WM (Unif.) & \csec{63.14} & \csec{96.89} & \csec{4.94} & \csec{96.68} & \csec{94.92} & \csec{5.15}\\
 & \method{}-WM (Spec.) & \cbest{70.65} & \cbest{97.52} & \cbest{3.82} & \cbest{97.35} & \cbest{96.01} & \cbest{4.92}\\
\midrule
C & Copy Current & 0.00 & 66.97 & 100.0 & 65.96 & 76.76 & 11.39\\
(210) & w/o Robot Vol. & \csec{53.83} & \csec{77.17} & \csec{15.29} & \csec{72.95} & \csec{78.18} & --\\
 & \method{}-WM (Unif.) & \cbest{66.47} & \cbest{81.45} & \cbest{13.49} & \cbest{77.63} & \cbest{82.19} & \cbest{3.53}\\
 & \textit{Oracle GT $\rightarrow$ VAE} & \textit{96.10} & \textit{96.67} & \textit{1.12} & \textit{94.10} & \textit{94.89} & --\\
\bottomrule
\end{tabular}
\end{table}

Table~\ref{tab:world} and Fig.~\ref{fig:qual_world} evaluate multi-step 4D prediction at horizon F8 ($\sim\!1.6\text{--}2.0\,\text{s}$).
Compared with action-free 4D flow (\emph{w/o Robot Vol.}), swept robot-volume conditioning in \textbf{\method{}-WM (Unif.)} boosts dynamic New~F1 by $+9.53\text{ pp}$ on A ($69.69\%$), $+24.50\text{ pp}$ on B ($63.14\%$), and $+12.64\text{ pp}$ on C ($66.47\%$), cuts Ghost residue ($4.94\%$--$13.49\%$), and lowers moving-object displacement EPE from $9.73$--$17.80\,\text{cm}$ to \textbf{$3.08$--$5.15\,\text{cm}$} (\textbf{$75.17\%$/$70.65\%$} New~F1 and \textbf{$2.83$/$4.92\,\text{cm}$} EPE with domain specialization).
Across all five morphologies in C, one unified model achieves $57.11\%$--$72.72\%$ New~F1 and $67.47\%$--$82.15\%$ Sem.~IoU without kinematic retargeting (per-embodiment breakdown in supplement).

\subsection{Policy Architecture and Visual-Bridge Ablations}
\label{sec:exp_ablations}

\begin{table}[t]
\centering
\footnotesize
\setlength{\tabcolsep}{2.2pt}
\caption{\textbf{Policy module decomposition} on LIBERO-Plus ($1{,}506$ scenarios, \%, corrected runner), ablating Pre-RoPE routing, robot-volume world pretraining (\emph{Rob.-WM} vs.\ action-free WM), and world-context cross-attention ($\mathcal{C}_t^{\mathrm{world}}$; lineage details in supplement; official native runner reaches \textbf{83.53\% / 84.00\%}).}
\label{tab:core_ablation}
\begin{tabular}{@{}cccrrrr@{}}
\toprule
Rob.-WM & $\mathcal{C}_t^{\mathrm{world}}$ & Pre-R. & Cam. & Noise & Rob. & All$\uparrow$\\
\midrule
\checkmark & \checkmark & \checkmark & \cbest{90.0} & \csec{91.4} & \cbest{60.1} & \cbest{81.67}\\
\checkmark & \checkmark & -- & \csec{86.7} & \cbest{92.2} & \csec{59.1} & \csec{80.68}\\
-- \textit{(AF)} & \checkmark & -- & \ctrd{80.8} & \ctrd{87.5} & \ctrd{48.0} & \ctrd{78.82}\\
\checkmark & -- & -- & 74.2 & 81.7 & 47.0 & 78.35\\
-- \textit{(AF)} & -- & -- & 74.2 & 79.4 & 42.9 & 74.77\\
-- & -- & -- & 71.2 & 77.0 & 45.5 & 75.30\\
\bottomrule
\end{tabular}
\end{table}

\begin{table}[t]
\centering
\footnotesize
\setlength{\tabcolsep}{1.7pt}
\caption{\textbf{Visual deployment bridge} from calibrated RGB to closed-loop control on LIBERO and LIBERO-Plus.}
\label{tab:visual_bridge}
\begin{tabular}{@{}lcrrrr@{}}
\toprule
Visual Bridge / Ablation & 3D Ft. & LIB. & Cam. & Sub. & Full$\uparrow$\\
\midrule
\textbf{\method{} (Full RGB)} & \checkmark & \cbest{98.65} & \cbest{86.7} & \csec{82.67} & \cbest{82.51}\\
$-$ Pooled 3D feat.\ ($F_t^{\mathrm{vol}}$) & -- & \csec{94.9} & \ctrd{84.2} & \cbest{82.93} & \csec{82.07}\\
$-$ Prototype spec.\ ($\mathcal{L}_{\mathrm{proto}}$) & \checkmark & \ctrd{92.5} & 82.9 & \ctrd{79.28} & \ctrd{79.01}\\
Oracle field + DA3 geom. & -- & 92.2 & 78.8 & 76.89 & --\\
\bottomrule
\end{tabular}
\end{table}

Tables~\ref{tab:core_ablation} and~\ref{tab:visual_bridge} ablate policy design and visual grounding downward from full performance (protocols in supplement):
\begin{itemize}
    \item \textbf{Policy modules (Table~\ref{tab:core_ablation}):} From the full policy (\textbf{81.67\%} overall, \textbf{90.0\%} Camera, \textbf{60.1\%} Robot on the corrected $1{,}506$ subset; $83.53\%/84.00\%$ native), replacing pre-RoPE K/V routing with post-RoPE drops Camera to $86.7\%$ ($80.68\%$ overall), confirming pre-RoPE prevents 4D-to-1D rotary mismatch. Substituting action-free world pretraining (\emph{AF}) drops Robot Initial States by $-11.1\text{ pp}$ ($48.0\%$), and removing world-context cross-attention ($\mathcal{C}_t^{\mathrm{world}}$) drops Camera to $74.2\%$ ($78.35\%$ overall; $74.77\%$--$75.30\%$ without both).
    \item \textbf{Visual deployment bridge (Table~\ref{tab:visual_bridge}):} From \textbf{\method{}~(Full RGB)} (\textbf{98.65\%} LIBERO, \textbf{82.51\%} full Plus, \textbf{86.7\%} subset Camera), removing pooled $2\,\text{cm}$ features $F_t^{\mathrm{vol}}$ lowers LIBERO ($98.65\% \rightarrow 94.9\%$), Camera ($86.7\% \rightarrow 84.2\%$), and full Plus ($82.51\% \rightarrow 82.07\%$), while removing prototype specialization ($\mathcal{L}_{\mathrm{proto}}$) drops full Plus by $-3.50\text{ pp}$ to $79.01\%$ ($76.89\%$ subset in early oracle-field + DA3 adaptation; zero-shot swaps in supplement).
\end{itemize}

\section{Conclusion}
\label{sec:conclusion}

We presented \method{}, an occupancy-native framework formulating manipulation world--action learning on a view-invariant $2\,\text{cm}$ metric 3D semantic occupancy field under dual Eulerian--Lagrangian supervision.
Through a shared causal 3D Occupancy VAE, \method{} unifies sensor-depth-free calibrated RGB-to-field perception, morphology-unified 4D world simulation (\method{}-WM) across five robot embodiments, and a compact pre-RoPE KV-shared policy ($0.8\text{B}$ policy, $0.2\text{B}$ 4D DiT core; $184.0\,\text{ms}$ compiled latency on one RTX~5090~D).
Operating purely from calibrated multi-view RGB without web-video generative backbones or large-scale external robot corpora, \method{} achieves $98.65\%$ on standard LIBERO, $82.51\%$ across all $10{,}030$ LIBERO-Plus perturbations ($85.62\%$ Camera Viewpoints), and $92.8\%$/$92.3\%$ on clean/randomized RoboTwin~2.0 (limitations and future work in supplement).

\clearpage
\section*{LLM Usage Statement}
Large language model assistants were used to help organize the manuscript structure, summarize related literature, inspect experiment logs, polish prose, and generate figure-layout and LaTeX build scripts.
The scientific-visualization skill from Scientific Agent Skills~\cite{scientificagentskills} informed figure formatting.
All method implementations, experimental executions, and reported numerical results were verified against primary experiment records by the authors.

\clearpage
\onecolumn
\phantomsection
\pdfbookmark[0]{Appendices}{appendices}
\newcommand{\tocrow}[3]{%
  \noindent\hyperref[#1]{\textcolor{black}{\textbf{#2}\hspace{0.55em}#3}}%
  \dotfill\hyperref[#1]{\textbf{\pageref*{#1}}}\par\vspace{2.5pt}%
}
\newcommand{\tocsec}[3]{%
  \vspace{6pt}\noindent\hyperref[#1]{{\normalsize\textcolor{black}{\textbf{#2.\hspace{0.45em}#3}}}}%
  \hfill\hyperref[#1]{{\normalsize\textbf{\pageref*{#1}}}}\par\vspace{3pt}%
}
\newcommand{\tocfig}[3]{%
  \noindent\hyperref[#1]{\textcolor{black}{\textbf{#2:}\hspace{0.45em}#3}}%
  \dotfill\hyperref[#1]{\textbf{\pageref*{#1}}}\par\vspace{2pt}%
}

\begin{center}
{\Large\bfseries Appendices}
\end{center}
\noindent{\large\textbf{Contents}}\par\vspace{4pt}
\hrule height 0.75pt
\vspace{6pt}
{\small
\noindent These appendices provide complete mathematical specifications, benchmark protocols, reproducibility provenance, and extended quantitative and qualitative analyses supporting the main paper.\par\vspace{3pt}

\tocsec{app:method_details}{Appendix A}{Method Implementation Details}
\begin{itemize}[leftmargin=1.4em,label={},itemsep=0.5pt,topsep=0pt]
  \item \tocrow{app:field_conventions}{A.1}{Field construction, coordinate conventions, and $19$-class semantic lattice (Table~\ref{tab:supp_paradigm_comp}, Fig.~\ref{fig:representation})}
  \item \tocrow{app:codec_details}{A.2}{Causal 3D Occupancy VAE architecture, residual encoding, and training objectives}
  \item \tocrow{app:perception_details}{A.3}{Calibrated RGB-to-field perception: depth-guided weights, crop intrinsics $S_m$, and $\mathcal{L}_{\mathrm{proto}}$}
  \item \tocrow{app:world_details}{A.4}{Action-conditioned 4D world objective, coarse displacement pooling, and sampling}
  \item \tocrow{app:policy_details}{A.5}{Asymmetric pre-RoPE memory routing and embodiment-masked action flow (Fig.~\ref{fig:attention_firewall})}
\end{itemize}

\tocsec{app:experiments}{Appendix B}{Experimental Details and Additional Results}
\begin{itemize}[leftmargin=1.4em,label={},itemsep=0.5pt,topsep=0pt]
  \item \tocrow{app:data_protocols}{B.1}{Data populations, pretraining provenance, regime comparability, and calibration fairness (Tables~\ref{tab:data_summary}--\ref{tab:supp_protocol_guide})}
  \item \tocrow{app:perception}{B.2}{Per-domain 3D perception, shared prototype specialization, and VAE isolation (Tables~\ref{tab:perception_domains}--\ref{tab:vae_isolation}, Fig.~\ref{fig:supp_perception_expanded})}
  \item \tocrow{app:world_selection}{B.3}{4D world simulation, all-channel clearance, cross-embodiment conditioning, and 3D EPE (Tables~\ref{tab:world_selection}--\ref{tab:c_embodiment_test}, Figs.~\ref{fig:supp_bowl_lift}--\ref{fig:supp_inference_world})}
  \item \tocrow{app:plus}{B.4}{World-model transfer, LIBERO-Plus seven-axis ablations, and boundary-complete recipe (Tables~\ref{tab:plus_groups}--\ref{tab:supp_boundary_diag}, Fig.~\ref{fig:supp_world_to_policy})}
  \item \tocrow{app:quick100}{B.5}{RoboTwin~2.0 joint clean+randomized bimanual protocol and execution rollouts (Table~\ref{tab:quick100}, Fig.~\ref{fig:policy_rollouts})}
  \item \tocrow{app:metrics}{B.6}{Metric definitions and spatial/temporal aggregation rules}
  \item \tocrow{app:deployment}{B.7}{Resident parameter accounting and single-GPU RTX~5090~D runtime profiling (Tables~\ref{tab:parameters}--\ref{tab:efficiency})}
  \item \tocrow{app:limitations}{B.8}{Limitations and future work}
\end{itemize}

\vspace{6pt}\noindent{\normalsize\textbf{Index of Supplementary Figures}}\par\vspace{3pt}
\begin{itemize}[leftmargin=1.4em,label={},itemsep=0.5pt,topsep=0pt]
  \item \tocfig{fig:representation}{Figure S1}{Prediction index sets across pixels, observed surface points, and metric 3D semantic lattices}
  \item \tocfig{fig:attention_firewall}{Figure S2}{Attention routing matrix and unified embodiment-masked action interface}
  \item \tocfig{fig:supp_perception_expanded}{Figure S3}{Post-VAE small-object recovery and local false-fill suppression on occluded targets}
  \item \tocfig{fig:supp_bowl_lift}{Figure S4}{Bowl lift transition: target arrival, $19$-channel free-space clearance, and exposed support}
  \item \tocfig{fig:supp_robot_condition}{Figure S5}{Unified \method{}-WM conditioned on swept 3D robot volumes across four embodiments}
  \item \tocfig{fig:supp_inference_world}{Figure S6}{Multi-horizon 4D semantic occupancy generation ($F_2, F_4, F_8$) and error inspection}
  \item \tocfig{fig:supp_world_to_policy}{Figure S7}{World-model pretraining transfer to single-prefill calibrated RGB policy control}
  \item \tocfig{fig:policy_rollouts}{Figure S8}{Recorded bimanual manipulation executions across Clean and Randomized RoboTwin~2.0 scenes}
\end{itemize}
}
\vspace{6pt}
\hrule height 0.75pt

\clearpage
\twocolumn
\raggedbottom
\appendix
\setcounter{figure}{0}
\setcounter{table}{0}
\renewcommand{\thefigure}{S\arabic{figure}}
\renewcommand{\thetable}{S\arabic{table}}
\renewcommand{\theHfigure}{appendix.\arabic{figure}}
\renewcommand{\theHtable}{appendix.\arabic{table}}
\numberwithin{equation}{section}
\setcounter{topnumber}{5}
\setcounter{dbltopnumber}{4}
\setcounter{totalnumber}{6}
\renewcommand{\topfraction}{.96}
\renewcommand{\dbltopfraction}{.96}
\renewcommand{\textfraction}{.03}
\renewcommand{\floatpagefraction}{.85}
\renewcommand{\dblfloatpagefraction}{.85}
\section{Method Implementation Details}
\label{app:method_details}

\subsection{Field construction and coordinate conventions}
\label{app:field_conventions}

The shared lattice has bounds $[-0.32,-0.72,-0.84]$ to $[0.96,0.72,0.92]$\,m in Cartesian $X,Y,Z$ order.
For Cartesian cell index $i$, its center is
\begin{equation}
    p(i)=p_{\min}+0.02(i+\tfrac12).
\end{equation}
Arrays store the reversed spatial order $Z,Y,X$.
For RoboTwin dual-arm robots, the reference origin is the midpoint of the two actual arm bases at episode initialization.
The positive $Y$ axis points from the right base toward the left base, positive $Z$ follows world up, and $X=Y\times Z$.
For LIBERO, the reference transform is the initial \texttt{robot0\_base} pose.
All transforms remain fixed over an episode, and wrist-camera poses are evaluated at the current observation time.
These conventions provide compatible metric coordinates while retaining each installation's robot-to-workspace placement.

\begin{figure*}[t]
\centering
\includegraphics[width=\textwidth]{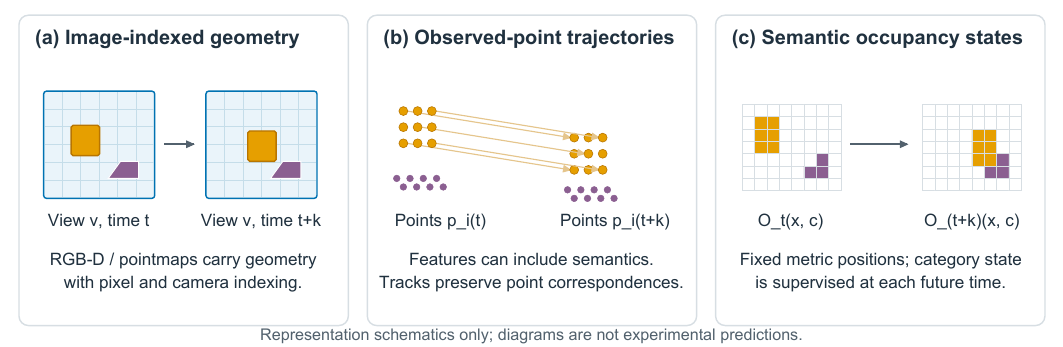}
\caption{Representation choices differ in their prediction index sets. RGB-D and pointmaps attach geometry to pixels; observed-point trajectories retain point correspondences and may contain semantic features. A semantic occupancy field decodes category occupancy at fixed metric locations. These panels illustrate representation formats, not model predictions or measured results.}
\label{fig:representation}
\end{figure*}

Simulator-derived targets are constructed from material geometry and recorded entity/link poses, including occupied material interiors while preserving empty container cavities.
Physical semantic metadata assign the coarse categories; task-role labels do not enter the field.
Entity support takes priority over structure at overlaps, and robot/entity contact can retain multiple labels.
Specifically, the $19$-channel multi-label lattice $\mathcal{G}$ ($88 \times 72 \times 64$ in $Z,Y,X$ at $2\,\text{cm}$ spacing; $405{,}504$ metric sites) comprises:
\begin{itemize}
    \item \textbf{Background \& unresolved geometry ($c \in \{0,1,2\}$):} \texttt{0:~unknown} (occupied geometry with unresolved semantic type), \texttt{1:~support} (tabletops and workspace fixtures), and \texttt{2:~room\_structure} (walls and fixed enclosures).
    \item \textbf{Robot embodiment ($c_{\mathrm{rob}} = 3$):} \texttt{3:~robot} (manipulator links, wrists, and grippers; also isolated into the aligned robot volume $B_t$).
    \item \textbf{Manipulable physical objects ($C_{\mathrm{obj}} = \{4,\dots,18\}$):} \texttt{4:~bottle/can}, \texttt{5:~open\_vessel} (mugs, bowls, cups), \texttt{6:~flat\_support} (plates, trays, coasters), \texttt{7:~storage\_container} (baskets, drawers, boxes), \texttt{8:~food}, \texttt{9:~packaged\_goods}, \texttt{10:~tool}, \texttt{11:~electronics}, \texttt{12:~appliance} (stoves, microwaves), \texttt{13:~furniture} (cabinets, racks), \texttt{14:~toy/block}, \texttt{15:~footwear}, \texttt{16:~publication}, \texttt{17:~signage}, and \texttt{18:~hygiene}.
\end{itemize}
An all-zero vector $0^{19}$ denotes empty free space; the current representation introduces no separate occlusion-uncertainty state.
Table~\ref{tab:supp_paradigm_comp} summarizes how this location-indexed 4D representation differs structurally from pixel-, ray-, and surface-point-indexed WAM paradigms (illustrated in Fig.~\ref{fig:representation}).

\begin{table*}[!t]
\centering
\scriptsize
\setlength{\tabcolsep}{2.5pt}
\caption{\textbf{Prediction formats used in spatial manipulation and world-action modeling.} Each row summarizes the represented state or supervised output of the cited method family. Fixed-coordinate occupancy directly supervises occupied and empty metric locations, while source-point displacement describes material motion. The manipulation world evaluation in this work uses recorded future robot volumes.}
\label{tab:supp_paradigm_comp}
\begin{tabular*}{\textwidth}{@{\extracolsep{\fill}}llll@{}}
\toprule
Representative family & Prediction index & State or motion target & Action interface\\
\midrule
Video WAMs~\cite{fastwam,fasterwam,cosmospolicy,lingbotva} & Image pixels & Future RGB frames & Learned action generation\\
Depth / pointmap WAMs~\cite{prismwam,flexpi,four_d_wam,wam4d} & Pixels / camera rays & Depth or 3D geometric outputs & Learned action generation\\
PointWorld / PointWAM~\cite{pointworld,pointwam} & Source surface points & 3D point trajectories & Planning / hand-motion retargeting\\
3D flow / geom.\ WAMs~\cite{gam,unitas} & Source surface pts / tokens & Future 3D geometry or point flow & Learned action generation\\
FetchBot / RoboOccWorld~\cite{fetchbot,robooccworld} & Metric occupancy cells & Current / future semantic occupancy & Static perception / action-free forecast\\
Driving OccWAM~\cite{occwam} & Metric occupancy cells & Future occupancy and ego-trajectory & Planar ego-motion generation\\
\midrule
\textbf{\method{}} & \textbf{Fixed 2\,cm workspace cells} & \textbf{Semantic occupancy + 3D displacement} & \textbf{Direct action expert}\\
\bottomrule
\end{tabular*}
\end{table*}

Training windows contain a current observation and eight futures at source record offsets $4,8,\ldots,32$.
Actual timestamps determine the physical offsets, including dataset-specific recording rates.
Current RGB, depth/calibration, geometry, and action anchors must refer to the same saved simulator state.
Future material correspondences use entity identities and poses to compute source-relative displacements.
For articulated geometry, correspondence follows the individual link.
Validity masks exclude missing correspondences, invalid geometry, and spatial padding.

\subsection{3D Occupancy VAE architecture and objectives}
\label{app:codec_details}

The 3D Occupancy VAE is a causal residual volumetric model with stage widths $96,192,384,384$ and $16$ latent channels.
Three spatial reductions give a factor of eight in each axis.
Temporal causal convolutions preserve the number of frames.
Training uses nine-frame clips at record stride four, with right padding excluded from reconstruction and KL terms.
The posterior mean is used for cached and evaluated latent states.
Let $\overline E_\psi$ denote the posterior-mean sequence encoder.
The cold current code $c_0=\overline E_\psi([O_0])_0$ is computed independently with an empty temporal prefix.
The future target code $Z^{\mathrm{seq}}_k=\overline E_\psi([O_0,\ldots,O_8])_k$ can depend on $O_0,\ldots,O_k$ through causal convolutions.
The residual target is consequently
\begin{equation}
 \Delta_k=\frac{Z^{\mathrm{seq}}_k-\mu}{\sigma}
          -\frac{c_0-\mu}{\sigma},\qquad k=1,\ldots,8.
\end{equation}
The causal sequence's index-zero output is not substituted for $c_0$ in the implemented batch assembly.
For robot conditioning, the current robot field is independently encoded, and future robot codes come from the separate causal robot-only sequence.
The VAE remains frozen throughout downstream optimization.

For per-class probabilities $p_c$ and binary labels $y_c$, union occupancy is
\begin{equation}
    p_{\cup}=1-\prod_{c=1}^{19}(1-p_c),\qquad
    y_{\cup}=\max_c y_c.
\end{equation}
We compute the soft-OR in log space.
Occupancy focal loss is weighted BCE on this union with focal exponent two.
Union Dice is
\begin{equation}
    \mathcal L_{\mathrm{Dice}}
    =1-\frac{2\sum p_{\cup}y_{\cup}+1}
                 {\sum p_{\cup}+\sum y_{\cup}+1}.
\end{equation}
Semantic BCE is evaluated at occupied target cells, with per-class weights calculated from training data.
The Lov\'asz term averages independent sigmoid-class losses over classes present in the valid batch/time volume.
Union occupancy supervision also penalizes predictions in empty target space.
The full VAE objective is
\begin{equation}
 \mathcal L_{\mathrm{VAE}}
 =\mathcal L_{\mathrm{occ}}+\mathcal L_{\mathrm{Dice}}
  +0.25\mathcal L_{\mathrm{sem}}+\mathcal L_{\mathrm{Lov}}
  +10^{-6}\mathcal L_{\mathrm{KL}}.
\end{equation}
Channelwise scene means and standard deviations are estimated only on the corresponding training data using the frozen VAE.
The same statistics are applied to current and future scene latents.
Robot-only latents use a learned normalization/projection in the world model and do not use these scene statistics.

\subsection{Perception, semantic prototypes, and volumetric feature coupling}
\label{app:perception_details}

\paragraph{Depth-consistency view weighting and crop intrinsics.}
The direct frontend accepts synchronized RGB $\{I_{t,v}\}_{v=1}^{N_v}$ of resolution $H \times W$, camera intrinsics $K_v$, camera-to-reference transforms $T_{\mathrm{ref}\leftarrow\mathrm{cam},t,v}$, view validity masks, and frozen DA3 Metric-Large predictions $(\widehat{D}_{t,v}, \alpha_{t,v})$ at \texttt{process\_res=504}.
Projecting each $4\,\text{cm}$ coarse lattice center $p \in \mathcal{G}_{\mathrm{coarse}}$ onto view $v$ yields image coordinates $\pi_v(p)$, ray depth $z_v(p)$, unit ray direction $d_v(p) \in \R^3$, and frustum visibility $m_{t,v}(p) \in \{0,1\}$.
Bilinearly sampling valid DA3 depth and confidence produces $(\widetilde{D}_{t,v}(p), \widetilde{\alpha}_{t,v}(p))$, signed depth residual $\delta_{t,v}(p) = z_v(p) - \widetilde{D}_{t,v}(p)$, and a $9$-D geometric cue vector
\begin{equation}
\begin{aligned}
    \xi_{t,v}(p) = \big[&\operatorname{clip}(\delta_{t,v}/0.25,-8,8),\;\operatorname{clip}(|\delta_{t,v}|/0.25,0,8),\\
    &\log(1+\widetilde{D}_{t,v}),\;\mathbb{I}_{\mathrm{dep}},\;\widetilde{\alpha}_{t,v},\\
    &\operatorname{clip}(z_v/3,-8,8),\;d_v(p)^\top\big]^\top.
\end{aligned}
\end{equation}
A lightweight scoring MLP $s_\theta(\xi_{t,v}(p))$ (masked to $-10^4$ when $m_{t,v}(p)=0$) defines the normalized cross-view depth-consistency weights used in the main-text volumetric lifting operator:
\begin{equation}
    w_{t,v}(p) = \frac{m_{t,v}(p)\exp\!\big(s_\theta(\xi_{t,v}(p))\big)}{\sum_{j=1}^{N_v} m_{t,j}(p)\exp\!\big(s_\theta(\xi_{t,j}(p))\big) + \varepsilon}.
\end{equation}
For multi-scale volumetric enhancement, we extract $M=4$ deterministic overlapping corner sub-crops of size $w_c \times h_c = \mathrm{round}(0.6W) \times \mathrm{round}(0.6H)$ at integer top-left offsets $(u_m, v_m) \in \{0, W-w_c\} \times \{0, H-h_c\}$ and resize each crop back to $W \times H$.
The exact analytical intrinsics update $K_{v,m} = S_m K_v$ (main-text Sec.~3.2) uses the $3\times 3$ affine scaling-and-shift matrix
\begin{equation}
    S_m = \begin{bmatrix}
        W / w_c & 0 & -(W / w_c)\,u_m \\
        0 & H / h_c & -(H / h_c)\,v_m \\
        0 & 0 & 1
    \end{bmatrix},
\end{equation}
lifting shared-backbone crop features under the same full-view weights $w_{t,v}(p)$ without rerunning DA3 on sub-crops, and fusing the $64$-channel enhanced volume into the $48$-channel, $4\,\text{cm}$ base volume via a zero-initialized $1\times 1\times 1$ residual gate (main-text multi-scale enhancement).
The 3D U-Net learns feature volumes at $4$, $8$, and $16$\,cm with widths $48$, $96$, and $96$, decodes back to $4$\,cm with skip connections, and applies a $24$-channel refinement stage on the $2$\,cm grid ($F_t^{\mathrm{vol}}$) before the $19$-channel sigmoid head.

\paragraph{Instance-balanced ROI and shared prototype objectives.}
In the main-text perception objective, $\mathcal{L}_{\mathrm{vol}}$ matches the VAE's union focal, union Dice, occupied semantic BCE ($\lambda_{\mathrm{sem}} = 0.25$), and Lov\'asz-sigmoid ($\lambda_{\mathrm{Lov}} = 1.0$) terms.
To suppress false-positive clutter and recover small targets:
(i)~$\mathcal{L}_{\mathrm{hn}}$ ($\lambda_{\mathrm{hn}} = 0.1$) evaluates class-wise BCE for each object class $c \in \{4,\dots,18\}$ over an equal mixture of the top-$1{,}024$ detached highest-scoring negative voxels and $1{,}024$ evenly spaced remaining negatives;
(ii)~$\mathcal{L}_{\mathrm{ent}}$ ($\lambda_{\mathrm{ent}} = 0.1$) forms a $2$-voxel-dilated 3D bounding-box ROI around each bound manipulation target and small entity ($\le\!128$ voxels), averaging class-$c$ BCE (over up to $128$ hard/random positives and $256$ negatives while excluding neighboring same-class instances and \texttt{unknown} cells) and full-ROI Dice; and
(iii)~$\mathcal{L}_{\mathrm{geom}}$ ($\lambda_{\mathrm{geom}} = 0.05$) applies union-object BCE+Dice over soft-OR object logits ($c \in \{4,\dots,18\}$) inside each target's $2$-voxel-dilated ROI against all-class empty background.
During semantic-consistency specialization, $\mathcal{L}_{\mathrm{proto}}$ projects sampled full-view 2D RGB+DA3 features ($160 \rightarrow 64$, $2{,}048$ view points + $64$ per entity) and 3D $F_t^{\mathrm{vol}}$ features ($24 \rightarrow 64$, $8{,}192$ voxels/frame) onto shared $19 \times 64$ $\ell_2$-normalized category prototypes $\{u_c\}_{c=1}^{19}$ via temperature-scaled cross-entropy ($\tau = 0.1$, $\lambda_{2\mathrm{D}} = 0.10$, $\lambda_{3\mathrm{D}} = 0.05$ over valid $c \ge 1$ labels; discarded at deployment).
All downstream VAE inputs are thresholded binary multilabel fields ($\ge\!0.5$).

In the full visual-bridge policy, $\mathrm{Pool}(F_t^{\mathrm{vol}})$ applies $4^3$ mean and max pooling to map the $24$-channel, $2\,\text{cm}$ feature volume to $48 \times 22 \times 18 \times 16$ ($8\,\text{cm}$), packs the $2^3$ subcells per $16\,\text{cm}$ VAE site into $384 \times 11 \times 9 \times 8$, and projects each site via $\Phi_{\mathrm{vol}}$ (LayerNorm-$384$ followed by a zero-initialized $384 \rightarrow 768$ linear layer) onto the $792$ current field tokens, while centering the auxiliary world residual target on $\Delta_k = z_k - \widehat{z}_0$.

\subsection{World objective and sampling}
\label{app:world_details}

The world backbone has $16$ layers, width $768$, $12$ attention heads, QK RMS normalization, four-axis rotary position encoding, and a small absolute spatial embedding.
The latent grid spacing is $0.16$\,m.
The current and future tokens have separate type indicators.
Robot-only features are normalized and projected to width $768$, then added at aligned spatial and temporal slots.
The world denoising clock is independent of the physical-time coordinates (while the main text writes rectified flow uniformly from noise to data, the world codebase equivalently parameterizes $(1-s)\Delta + s\epsilon$ with velocity target $\epsilon - \Delta$, SmoothL1 $\beta=0.01\,\text{m}$, $\lambda_{\mathrm{disp}}=20$, and $\lambda_{\mathrm{world}}=1$, integrating $s$ from $1$ to $0$).

Physical displacement labels are downsampled using
\begin{equation}
 \overline f_k(v)=
 \frac{\sum_{p\in\mathcal B(v)}w_k(p)f_k(p)}
      {\max(1,\sum_{p\in\mathcal B(v)}w_k(p))},
\end{equation}
where $\mathcal B(v)$ contains the $8^3$ fine cells of latent cell $v$ and $w_k$ selects valid source robot/entity support.
A latent target is valid if its support count is positive.
The displacement head outputs three channels on this latent grid.
It reads the final world-transformer features after final normalization and the world noise-time output modulation.
The head is a width-preserving linear layer, SiLU, and a linear projection to three coordinates.
During training, it is evaluated at the same randomly sampled RF noise time $s$ as the latent velocity head.
It receives the noisy residual, current conditions, and future robot conditions through the shared world features.
The loss averages valid coordinates separately for each horizon and then averages all eight horizons.
Writing $e_{ickv}$ for the RF error, $w_{iv}\in[0,1]$ for pooled spatial validity, and $r_{ikv}$ for latent displacement validity gives
\begin{align}
 \mathcal L_{\mathrm{RF}}&=\frac18\sum_{k=1}^8
 \frac{\sum_{i,c,v}w_{iv}e_{ickv}^2}
      {\max(1,16\sum_{i,v}w_{iv})},\\
 \mathcal L_{\mathrm{disp}}&=\frac18\sum_{k=1}^8
 \frac{\sum_{i,d,v}r_{ikv}\rho_{0.01}
         (\widehat f_{idkv}-\overline f_{idkv})}
      {\max(1,3\sum_{i,v}r_{ikv})}.
\end{align}
Sums run across the distributed global batch and latent spatial sites; $c$ indexes the 16 latent channels and $d$ the three displacement coordinates.
A horizon without valid displacement support contributes zero, retaining the outer factor $1/8$.
Several material parts can share a $16$\,cm latent cell, so support averaging can mix their motions or cancel opposite displacements.
The auxiliary target is therefore a coarse source-support mean rather than a distinct trajectory for each material point.
There is no semantic decoder loss in this world objective.

For explicit world generation, initialize the residual with Gaussian noise and integrate the learned velocity backward from $s=1$ to $0$.
For causal decoding, concatenate the current latent with the generated future sequence, undo the scene normalization, and decode the full sequence once.
The decoded current frame is discarded when scoring future predictions.
Decoded-field metrics consume only the latent velocity from each Euler forward.
For terminal 3D displacement EPE evaluation, after completing all 20 Euler residual updates, one clean forward pass at $s=0$ on the resulting normalized residual latent reads out the predicted $16\,\text{cm}$ displacement field $\widehat{f}_k(v) \in \R^3$ without calling the volumetric decoder.
Future robot geometry in the conditional experiments comes from recorded trajectories.
Executing arbitrary control sequences through a simulator or a kinematic model to construct new robot-field conditions is outside the implemented evaluation interface.

\subsection{Observation attention and action encoding}
\label{app:policy_details}

\begin{figure*}[t]
\centering
\includegraphics[width=\textwidth]{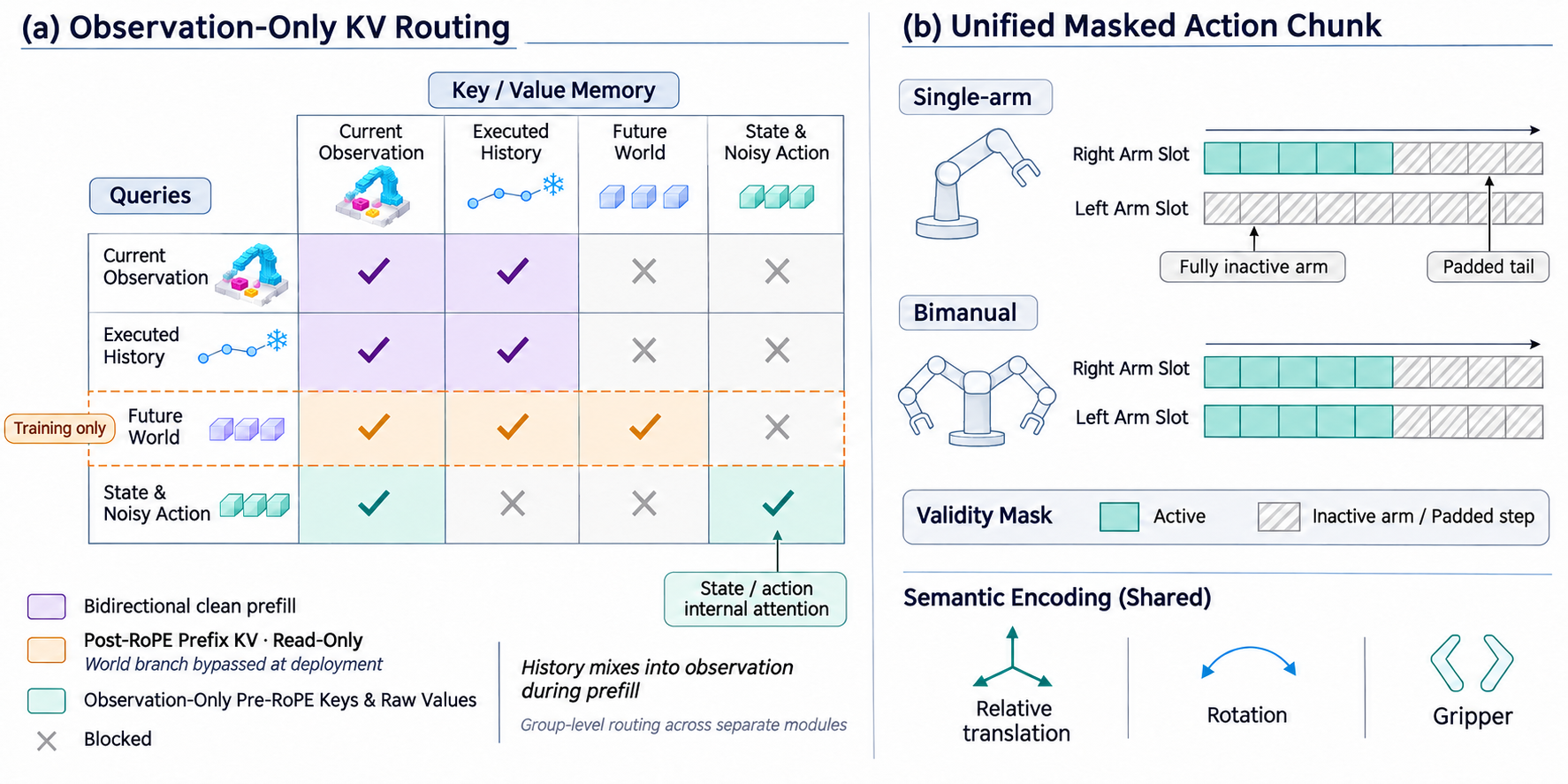}
\caption{\textbf{Attention routing and unified dual-arm action interface.}
Rows indicate queries and columns indicate key/value memory.
Current observations and executed history mix bidirectionally; the training world branch reads their post-RoPE cache.
The action expert reads observation-only pre-RoPE keys and values, isolating control from direct history slots and future world tokens, while validity masks disable inactive arms and padded steps.}
\label{fig:attention_firewall}
\end{figure*}

The trainable Florence observation encoder jointly conditions on visual and language inputs~\cite{florence2}.
The main image's global and spatial tokens are jointly encoded with instruction tokens by the bidirectional language encoder.
The auxiliary image uses the shared vision tower.
Features are projected to width $768$.
Depth is backprojected before Fourier encoding and subpatch aggregation.
Spatial visual tokens receive the resulting three-dimensional embeddings; global and text tokens use nonspatial rotary masks.
Invalid depth disables geometric contributions while retaining valid RGB content.

The clean prefix contains current field, visual--language, and executed-history tokens.
Its modulation is independent of world and action noise levels.
At layer $l$, the observation cache has keys and values with shape $B\times12\times N_{\mathrm{obs}}\times64$ over observation slots (excluding history slots after bidirectional prefix mixing).
In our flagship pre-RoPE configuration, $K_l$ exports QK-RMS-normalized keys prior to 4D rotary encoding (whereas post-RoPE variants export rotated keys; world-branch keys always retain post-RoPE encoding).
We transpose and concatenate all twelve heads to obtain $K_l,V_l\in\R^{B\times N_{\mathrm{obs}}\times768}$ and apply separate learned affine maps,
\begin{equation}
 K_l^a=K_lW_l^K+b_l^K,\qquad
 V_l^a=V_lW_l^V+b_l^V.
\end{equation}
Here $W_l^{K,V}\in\R^{768\times384}$.
The outputs are reshaped to $B\times6\times N\times64$ and concatenated with the action expert's own state/action keys and values.
All observation heads participate through these projections; there is no head-selection rule or second observation RoPE.
The cache is not detached during training, so action loss gradients propagate through both projections and the shared observation backbone.
World attention additionally reads valid history slots and its own future tokens.
Neither future world tokens nor future robot conditions write into the clean cache.
The action expert has width $384$, $16$ layers, and six heads.
Its state query can read observations and itself, while action queries read observations, state, and the action chunk.

For each arm with anchor pose $(p_0,R_0)$, target pose $(p_j,R_j)$, and opening $g_j\in[0,1]$, we encode
\begin{equation}
 a_j=\left[10(p_j-p_0),\;
       \operatorname{rot6D}(R_0^\top R_j)-e_6,\;g_j\right].
\end{equation}
Here $e_6=(1,0,0,0,1,0)$ is the identity-rotation encoding.
Translations use the shared reference axes and one anchor per chunk.
The current state stores absolute reference-frame position in meters, the first two rotation columns, and opening.
LIBERO uses the right arm slot; the left is masked.
Its action targets recover controller goals from recorded delta-OSC commands, with unrecoverable early orientation goals masked.
RoboTwin uses both arm slots and recorded next end-effector targets at their physical timestamps.
Native adapters convert decoded targets to each controller's world-coordinate and TCP convention.

Action noise, inputs, outputs, and loss terms are masked by valid dimensions.
Single-domain training divides summed squared error by the global valid-component count.
Individual samples and components with no valid supervision contribute zero to both sums; a globally empty action batch raises an error before division.
This is the ratio over all valid batch components, not the mean of separately normalized sample losses.
Executed history is encoded with a frozen trajectory encoder; the current policy uses $80\%$ full, $10\%$ empty, and $10\%$ shortened history during training.
Available history is truncated before encoding.
LIBERO training samples equivalent training captions with probability $0.75$ and canonical captions with probability $0.25$.
\ifextendedresults
In boundary-complete WAM continuation (Sec.~\ref{app:plus}), the sampled instruction string is synchronized identically across Florence-2 ($\mathcal{T}_{\mathrm{vlm}}$) and UMT5 ($\mathcal{C}_t^{\mathrm{world}}$), and terminal trajectory anchors within the final $32$ source frames retain valid action supervision ($H=20$) while masking out-of-range future world horizons ($k \in \{1,\dots,8\}$) in $\mathcal{L}_{\mathrm{world}}$.
\fi
Photometric augmentation changes brightness, contrast, saturation, and hue while preserving the paired geometry.

The full-context policy initializes the world trunk and multimodal geometric context/cross-attention modules from the domain-specialized \method{}-WM (or the unified multi-domain \method{}-WM for cross-domain training) alongside the pretrained visual--language, history-adapter, and action-expert modules, optimizing with global batch 512, linear warmup, and AdamW ($\beta=(0.9,0.95)$, learning rates $10^{-5}$ for world/Florence and $10^{-4}$ for action/adapter modules).
\ifextendedresults
The boundary-complete recipe uses global batch 128 with the same module-specific learning-rate ratio.
\fi
Policy inference computes one clean prefill, initializes the masked action chunk from Gaussian noise, and takes ten Euler updates from $\gamma=0$ to $1$.
Future world predictions and future robot-field conditions are excluded from this closed-loop action path.

\section{Experimental Details and Additional Results}
\label{app:experiments}

\subsection{Data populations, calibration fairness, and pretraining provenance}
\label{app:data_protocols}
We construct $2\,\text{cm}$ semantic occupancy datasets from RoboTwin~2.0~\cite{robotwin} (\textbf{A}), LIBERO~\cite{libero} (\textbf{B}), and a five-embodiment workspace collection (\textbf{C}). For 3D Occupancy VAE, RGB-to-field perception, and \method{}-WM pretraining, Domain~A uses $2{,}432$ clean training and $50$ validation demonstrations across $50$ RoboTwin tasks ($538{,}145$ training frames; $460{,}321$ training and $9{,}163$ validation windows); Domain~B uses $1{,}960$ training and $40$ validation demonstrations across the four LIBERO suites ($332{,}041$ training frames and $263{,}441$ standard F8 windows); and Domain~C covers $20$ manipulation tasks across five distinct robot morphologies---ARX-X5, ALOHA AgileX, Franka Panda, Piper, and UR5-WSG---grouped by task and scene seed into $508$ training and $55$ held-out test scene groups ($1{,}698/187$ trajectories and $225{,}153/24{,}388$ frames), where all five embodiments occur on both sides of the scene split.

\begin{table*}[t]
\centering
\small
\caption{Training data and held-out trajectory populations. A/B hold out demonstrations within their benchmark tasks; C groups task--scene seeds across all embodiments. C includes the same five embodiments on both sides. Frame counts refer only to retained training trajectories, not evaluation episodes or additional external pretraining.}
\label{tab:data_summary}
\begin{tabular}{@{}llrrrr>{\raggedright\arraybackslash}p{0.24\textwidth}@{}}
\toprule
Domain & Source & Tasks & Train demos & Held-out demos & Train frames & Role\\
\midrule
A & RoboTwin & 50 & 2,432 & 50 & 538,145 & Perception, VAE, world, dual-arm policy\\
B & LIBERO & 40 & 1,960 & 40 & 332,041 & Perception, VAE, world, single-arm policy\\
C & Multi-embodiment collection & 20 & 1,698 & 187 & 225,153 & Perception, VAE, and world transfer\\
\midrule
Total & & -- & 6,090 & 277 & 1,095,339 & Separate downstream policy adaptation\\
\bottomrule
\end{tabular}
\end{table*}

\begin{table*}[!t]
\centering
\scriptsize
\setlength{\tabcolsep}{2.2pt}
\caption{\textbf{Module initialization, pretraining provenance, and deployment footprint in \method{}.} No web-scale generative video backbones or external multi-source robot teleoperation corpora are used; the occupancy and world networks are initialized randomly and pretrained on the $6{,}090$-trajectory A+B+C corpus, and the LIBERO action expert is trained on the $1{,}960$ B demonstrations.}
\label{tab:supp_provenance}
\begin{tabular*}{\textwidth}{@{\extracolsep{\fill}}llllrr@{}}
\toprule
Component & Init.\ Source & Stage Status & Supervision / Role & Profiled (M) & Flagship (M)\\
\midrule
DA3 Metric-Large~\cite{da3} & Public prior & Frozen & Per-view metric depth \& conf. & 334.17 & 334.17\\
RGB-to-Field U-Net + Enh. & Random init. & Trained A+B+C (+B) & $2\,\text{cm}$ field \& $F_t^{\mathrm{vol}}$ & 2.44 & 2.44\\
Shared 2D/3D Prototypes & Random init. & Train-only ($\mathcal{L}_{\mathrm{proto}}$) & Category boundary alignment & 0.00 & 0.00\\
Causal 3D Occupancy VAE & Random init. & Pretrained, frozen & $8\times$ spatial / $1\times$ time & 140.63\textsuperscript{a} & 140.63\textsuperscript{a}\\
Trajectory History Encoder & 1D tokenizer & Frozen & Executed gripper history $\mathcal{T}_{\mathrm{hist}}$ & 1.85 & 1.85\\
UMT5 Text Encoder~\cite{umt5} & Public text enc. & Frozen ($\mathcal{C}_t^{\mathrm{world}}$) & Instruction context tokens & --\textsuperscript{b} & Cached\textsuperscript{b}\\
Florence-2 VLM~\cite{florence2} & Public VLM & Fine-tuned (policy) & Grounded RGB + text $\mathcal{T}_{\mathrm{vlm}}$ & 570.71 & 570.71\\
Vis.\ / Hist.\ / $\Phi_{\mathrm{vol}}$ Proj. & Random (0-init $\Phi_{\mathrm{vol}}$) & Trained (WM / policy) & Multimodal \& sub-voxel proj. & 16.53 & 16.83\\
4D World DiT + Context & Random init. & Pretrained, co-adapted & 4D RF + disp.\ \& clean prefill & 118.42 & 160.35\\
Masked Action Expert & Random init. & Trained (policy) & $10$-step Euler action flow & 53.32 & 53.32\\
\midrule
\multicolumn{4}{@{}l}{\textbf{Policy-only subtotal / Full resident RGB-to-action total}} & \textbf{758.97 / 1,238.06} & \textbf{801.21 / 1,280.30}\\
\bottomrule
\end{tabular*}
\par\vspace{2pt}
\begin{minipage}{\textwidth}
\scriptsize
\textsuperscript{a}Only the $57.45\text{M}$ causal VAE encoder executes during closed-loop control; the $83.17\text{M}$ 3D decoder $D_\psi$ is bypassed at test time. \textsuperscript{b}Full-context \method{} retains $41.93\text{M}$ multimodal world-context / cross-attention layers inside the $160.35\text{M}$ world trunk ($213.67\text{M}$ 4D DiT core with the $53.32\text{M}$ action expert); task instruction embeddings can be encoded once per episode.
\end{minipage}
\end{table*}

\begin{table*}[!t]
\centering
\scriptsize
\setlength{\tabcolsep}{2.2pt}
\caption{\textbf{Guide to policy evaluation regimes and within-block comparability.} Rows within each experimental regime share identical observation modalities, scenario splits, and simulation runners, whereas scores across distinct regimes evaluate different scientific questions and are not directly subtracted.}
\label{tab:supp_protocol_guide}
\begin{tabular*}{\textwidth}{@{\extracolsep{\fill}}lllll@{}}
\toprule
Evaluation Regime & Scientific Question Isolated & Observation Interface & Benchmark Split \& Runner & Reference Tables (Anchor)\\
\midrule
Policy Module Ablations & 4D WM transfer, $\mathcal{C}_t^{\mathrm{world}}$, Pre-RoPE & Oracle field + measured depth & $1{,}506$ subset, corrected & Table~4, Table~\ref{tab:plus_groups}A (\textbf{81.67\%})\\
Zero-Shot Input Swaps & 3D field vs.\ 2D patch-depth shift & Fixed policy; swap field \& DA3 & LIBERO \& $1{,}506$ subset, corr. & Table~\ref{tab:plus_groups}B (79.95\% to 35.46\%)\\
Main RGB Deployment & Sensor-depth-free closed-loop SOTA & Calibrated RGB + DA3 + VAE & LIBERO, Full Plus, RoboTwin~2.0 & Tables~1, 5, \ref{tab:plus_groups}C, \ref{tab:quick100} (\textbf{82.51\%})\\
Boundary \& Synced-Text & Tail anchors + synced text + opt. & Identical calibrated RGB stack & Full Plus ($10{,}030$, native) & Table~\ref{tab:supp_boundary_diag} (\textbf{87.34\%} / \textbf{92.62\%} Cam.)\\
\bottomrule
\end{tabular*}
\end{table*}

ABC joint pretraining samples domains with frame-proportional probabilities ($49.13\%$, $30.31\%$, and $20.56\%$) and uniform task sampling within each domain. VAE anchors are sampled from recorded frames; world sampling balances ordinary and moving-entity windows. Latent normalization and category weights use training data only. Coordinate construction and semantic labels are specified in Sec.~\ref{app:field_conventions}.

\paragraph{Pretraining provenance (``from scratch'' scope) and baseline conventions.}
Table~\ref{tab:supp_provenance} identifies the initialization of each component. We train the occupancy VAE, learned RGB-to-field modules and 4D world model from random initialization on the $6{,}090$ A+B+C training demonstrations. Downstream policies inherit the pretrained world trunk and adapt per benchmark ($1{,}960$ LIBERO demonstrations on Domain~B; $50$ clean + $500$ randomized demonstrations per task under the standard RoboTwin~2.0 multi-task protocol). DA3 Metric-Large~\cite{da3} supplies a frozen monocular geometry prior, UMT5~\cite{umt5} supplies frozen text context, and Florence-2~\cite{florence2} supplies a pretrained visual--language encoder that is fine-tuned with the policy. Parameter and pretraining counts for external methods in main-text Table~1 follow their publications, and their reported LIBERO-Plus averages retain the original aggregation.

\paragraph{Benchmark protocols, regime comparability, and camera-calibration fairness.}
Table~\ref{tab:supp_protocol_guide} summarizes the four policy evaluation regimes reported across the main paper and supplement, clarifying which comparisons share identical input modalities, splits, and simulation runners. Standard LIBERO evaluates $40$ tasks across $50$ official initial states per task ($2{,}000$ episodes total) under MuJoCo~3.3.2 ($512^2$ perception views, $256\!\rightarrow\!224$ policy views, $400/400/400/700$-step suite horizons, $30$ settling steps, seed $42$). LIBERO-Plus~\cite{liberoplus} evaluates all $10{,}030$ out-of-distribution scenarios across seven perturbation axes alongside the deterministic $15\%$ stratified subset ($1{,}506$ scenarios, including $240$ Camera Viewpoints cases). For RoboTwin~2.0 we report Clean and Randomized performance separately using native task success predicates (Sec.~\ref{app:quick100}).

Under LIBERO-Plus camera perturbations, the policy receives the intrinsics and camera poses of the displaced views in the episode reference frame, with the wrist-camera transform evaluated online at the current joint configuration via forward kinematics. Thus the Camera Viewpoints score measures closed-loop control under displaced but calibrated camera mounts without depth sensors or privileged object poses. Crucially, camera calibration alone does not yield viewpoint robustness: on the same $240$ subset Camera scenarios, replacing measured patch geometry zero-shot with frozen DA3 drops accuracy from $82.9\%$ to $32.9\%$ despite identical calibrated extrinsics (Table~\ref{tab:plus_groups} Panel~B), while ablating world-context cross-attention ($\mathcal{C}_t^{\mathrm{world}}$) or pre-RoPE memory routing drops Camera accuracy from $90.0\%$ to $74.2\%$ and $86.7\%$, respectively (Table~\ref{tab:plus_groups} Panel~A).

\subsection{Perception protocol, prototype specialization, and VAE isolation}
\label{app:perception}
\label{app:codec}
\label{sec:exp_codec_isolation}
The perception frontend reconstructs the current 3D semantic field from synchronized multi-view RGB and camera calibration. Frozen DA3 Metric-Large (\texttt{process\_res=504}) supplies per-view metric depth and features; the learned frontend performs depth-guided cross-view 3D lifting, and multi-scale volumetric enhancement extracts four fixed $0.6\times$ overlapping high-resolution crops per view with analytically updated intrinsics ($S_m K_v$) to inject a gated $48$-channel 3D volume residual. Post-VAE rows re-encode the thresholded binary field ($\ge\!0.5$) with the frozen causal 3D Occupancy VAE and decode back to $2\,\text{cm}$.

\begin{figure*}[!t]
\centering
\includegraphics[width=0.96\textwidth]{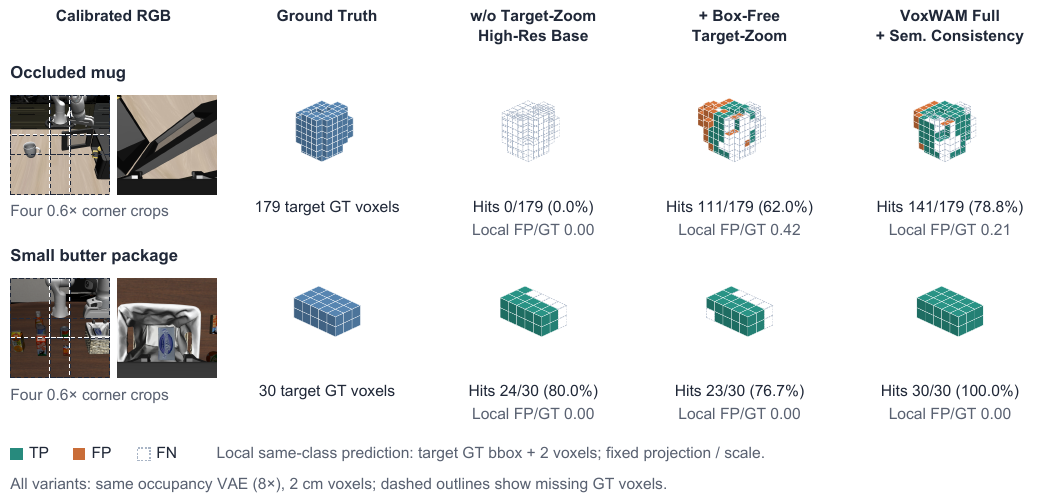}
\caption{\textbf{Small-object recovery after VAE encoding and decoding.} Each row uses the same calibrated RGB pair, projection, and $2$-voxel-dilated ROI crop across all variants. Multi-scale volumetric enhancement recovers $111/179$ occluded mug voxels, up from $0/179$. Adding shared 2D/3D prototype alignment recovers $141/179$ mug voxels, halves local FP/GT from $0.42$ to $0.21$, and recovers all $30/30$ butter-package voxels.}
\label{fig:supp_perception_expanded}
\end{figure*}

Low-resolution perception variants use A/C $320\!\times\!240$ and B $128\!\times\!128$ source images, whereas the instance-balanced HD and multi-scale enhancement frontends operate at native A/C $448\!\times\!336$ and B $512\!\times\!512$ across the same 96 held-out frames (32 per domain; 203 small entities and 127 bound manipulation targets; per-domain breakdowns in Table~\ref{tab:perception_domains} and Table~\ref{tab:vae_isolation} Panel~B). Evaluating the HD frontend at reduced $256^2$ input resolution yields $89.69\%$ semantic IoU, $5.38\%$ FP/GT, and $90.91\%$ small-entity recall versus $91.27\%$, $4.54\%$, and $92.17\%$ at native training resolutions. Adding shared 2D/3D prototype supervision ($\mathcal{L}_{\mathrm{proto}}$, Table~\ref{tab:supp_progressions}) on LIBERO raises post-VAE LIBERO semantic IoU on the 32 held-out frames to $95.68\%$ and target recall on the 40 held-out targets from $90.84\%$ to $92.74\%$, while reducing clean-ROI false fill from $8.89\%$ to $5.93\%$ and retaining $99.36\%$ of raw true-positive target voxels after VAE compression (illustrated in Fig.~\ref{fig:supp_perception_expanded}).

\begin{table}[t]
\centering
\footnotesize
\setlength{\tabcolsep}{2.5pt}
\caption{\textbf{Per-domain RGB-to-field breakdown} on 32 held-out frames per domain (instance-balanced HD frontend, \%). \emph{IoU} is semantic micro-IoU, \emph{Small R} is voxel-weighted matching-class recall, and \emph{Zero} counts zero-hit small entities over domain support. \emph{Post-VAE} re-encodes and decodes the predicted field through the frozen 3D Occupancy VAE.}
\label{tab:perception_domains}
\begin{tabular}{llrrrr}
\toprule
Domain & Output & IoU$\uparrow$ & FP/GT$\downarrow$ & Small R$\uparrow$ & Zero$\downarrow$\\
\midrule
A (RoboTwin) & Direct & 95.07 & 2.43 & 87.67 & 0/31\\
 & Post-VAE & 95.61 & 2.09 & 85.80 & 0/31\\
B (LIBERO) & Direct & 92.42 & 3.94 & 95.47 & 0/141\\
 & Post-VAE & 93.26 & 3.24 & 94.26 & 0/141\\
C (Five-embod.) & Direct & 80.93 & 13.00 & 87.61 & 1/31\\
 & Post-VAE & 80.45 & 13.24 & 84.09 & 2/31\\
\bottomrule
\end{tabular}
\end{table}

\begin{table*}[!t]
\centering
\scriptsize
\setlength{\tabcolsep}{3.5pt}
\caption{\textbf{Shared 2D/3D prototype alignment ($\mathcal{L}_{\mathrm{proto}}$) on LIBERO perception} ($40$ bound manipulation targets across $32$ held-out LIBERO frames, \%, zero missed targets). Prototype specialization sharpens local category boundaries, halves local false fill, and raises scene-level post-VAE semantic IoU on the $32$ LIBERO frames to \textbf{95.68\%} at zero inference cost.}
\label{tab:supp_progressions}
\begin{tabular*}{\textwidth}{@{\extracolsep{\fill}}llrrrrrr@{}}
\toprule
Perception Frontend Recipe & Scope & Raw Targ.~R$\uparrow$ & Post-VAE R$\uparrow$ & Clean-ROI P$\uparrow$ & ROI FP/GT$\downarrow$ & VAE Ret.$\uparrow$ & Zero-hit$\downarrow$\\
\midrule
Multi-scale Vol.\ Enhancement & A+B+C joint & 92.45 & 90.84 & 91.24 & 8.89 & 98.93 & 0\\
\textbf{+ Prototype Alignment ($\mathcal{L}_{\mathrm{proto}}$)} & + LIBERO spec. & \cbest{93.01} & \cbest{92.74} & \cbest{94.04} & \cbest{5.93} & \cbest{99.36} & \cbest{0}\\
\bottomrule
\end{tabular*}
\end{table*}

\begin{table*}[!t]
\centering
\small
\setlength{\tabcolsep}{6pt}
\caption{\textbf{Isolating the frozen 3D Occupancy VAE from perception and 4D forecasting} (\%). \emph{Panel A} evaluates temporal sequence reconstruction on held-out T9 clips (static-filtered object IoU and equal-weight moving-small recall). \emph{Panel B} evaluates the same 96 held-out current frames before and after VAE round-trip compression for the instance-balanced HD frontend. \emph{Panel C} compares F8 future predictions of the unified \method{}-WM against the matched Future GT $\rightarrow$ VAE reference on all 210 C-domain test windows.}
\label{tab:vae_isolation}
\begin{tabular}{@{}llrrrr@{}}
\toprule
\multicolumn{6}{l}{\textit{A. GT $\rightarrow$ VAE: held-out temporal sequence reconstruction}}\\
Domain & Occupancy VAE & T9 clips & Obj.\ IoU$\uparrow$ & Moving-small R$\uparrow$ & Entity-frames\\
\midrule
A (RoboTwin) & Causal 3D Occupancy VAE & 50 & 96.99 & 98.14 & 301\\
B (LIBERO) & Causal 3D Occupancy VAE & 40 & 96.26 & 98.86 & 576\\
C (Five-embodiment) & Causal 3D Occupancy VAE & 70 & 95.32 & 96.97 & 466\\
\midrule
\multicolumn{6}{l}{\textit{B. Current-frame isolation: identical observations, labels, and frozen 3D VAE}}\\
Domain ($n$) & Route & Semantic IoU$\uparrow$ & FP/GT$\downarrow$ & Small R$\uparrow$ & Zero-hit$\downarrow$\\
\midrule
ABC (96) & GT $\rightarrow$ VAE & 98.86 & 0.63 & 98.39 & 1\\
ABC (96) & RGB $\rightarrow$ field & 91.73 & 4.57 & 93.00 & 1\\
ABC (96) & RGB $\rightarrow$ field $\rightarrow$ VAE & 92.28 & 4.11 & 91.32 & 2\\
A (32) & GT $\rightarrow$ VAE & 99.28 & 0.42 & 98.60 & 0\\
A (32) & RGB $\rightarrow$ field & 95.07 & 2.43 & 87.67 & 0\\
A (32) & RGB $\rightarrow$ field $\rightarrow$ VAE & 95.61 & 2.09 & 85.80 & 0\\
B (32) & GT $\rightarrow$ VAE & 99.49 & 0.29 & 99.45 & 0\\
B (32) & RGB $\rightarrow$ field & 92.42 & 3.94 & 95.47 & 0\\
B (32) & RGB $\rightarrow$ field $\rightarrow$ VAE & 93.26 & 3.24 & 94.26 & 0\\
C (32) & GT $\rightarrow$ VAE & 95.17 & 2.64 & 93.60 & 1\\
C (32) & RGB $\rightarrow$ field & 80.93 & 13.00 & 87.61 & 1\\
C (32) & RGB $\rightarrow$ field $\rightarrow$ VAE & 80.45 & 13.24 & 84.09 & 2\\
\midrule
\multicolumn{6}{l}{\textit{C. Future-state isolation: identical C-domain F8 windows ($n=210$)}}\\
Domain & Route & New F1$\uparrow$ & Obj.\ IoU$\uparrow$ & Ghost$\downarrow$ & Robot IoU$\uparrow$\\
\midrule
C & Future GT $\rightarrow$ VAE (VAE reference) & 96.10 & 96.67 & 1.12 & 98.88\\
C & \method{}-WM (Unified) & 66.47 & 81.45 & 13.49 & 98.44\\
\bottomrule
\end{tabular}
\end{table*}

Each complete VAE evaluation covers 912 cold frames and 196 T9 clips ($1{,}108$ cases, $2{,}676$ frame evaluations). Table~\ref{tab:vae_isolation} isolates causal 3D VAE compression from perception and world prediction: Panel~A shows temporal dynamic-object IoU of $95.32\%$--$96.99\%$ and moving-small recall of $96.97\%$--$98.86\%$; Panel~B provides per-domain current-frame breakdowns showing high fidelity on A/B ($95.61\%$/$93.26\%$ post-VAE IoU) alongside harder multi-embodiment clutter in C ($80.45\%$); and Panel~C compares F8 future predictions of the unified \method{}-WM on all 210 C test windows against the matched Future GT $\rightarrow$ VAE reconstruction reference ($96.10\%$ New F1, $96.67\%$ Obj.~IoU, $1.12\%$ Ghost vs.\ $66.47\%$, $81.45\%$, $13.49\%$), confirming that predictive dynamics rather than latent compression account for remaining forecasting error.

\subsection{4D world simulation, cross-embodiment conditioning, and 3D displacement}
\label{app:world_selection}
\method{}-WM employs a width-768, 16-layer, 12-head 4D spatiotemporal DiT with 4-axis rotary embeddings in the frozen 3D Occupancy VAE latent space, optimizing residual rectified-flow MSE plus $20\times$ SmoothL1 physical displacement over offsets $4,8,\ldots,32$ (20 Euler sampling steps).

\begin{table}[t]
\centering
\footnotesize
\setlength{\tabcolsep}{2.8pt}
\caption{\textbf{Unified vs.\ domain-specialized \method{}-WM} at final horizon F8 on fixed validation windows (A: $150$, B: $160$), sharing the frozen 3D Occupancy VAE (\%, EPE in cm).}
\label{tab:world_selection}
\begin{tabular}{@{}llrrrr@{}}
\toprule
Domain & \method{}-WM Recipe & New F1$\uparrow$ & Obj.\ IoU$\uparrow$ & Ghost$\downarrow$ & Disp.$\downarrow$\\
\midrule
A & Unified (A+B+C) & 69.69 & 95.20 & 6.34 & 3.08\\
 & Domain-specialized & \cbest{75.17} & \cbest{96.00} & \cbest{4.23} & \cbest{2.83}\\
\midrule
B & Unified (A+B+C) & 63.14 & 96.89 & 4.94 & 5.15\\
 & Domain-specialized & \cbest{70.65} & \cbest{97.52} & \cbest{3.82} & \cbest{4.92}\\
\bottomrule
\end{tabular}
\end{table}

\begin{table}[t]
\centering
\footnotesize
\setlength{\tabcolsep}{3.5pt}
\caption{\textbf{Cross-embodiment 4D world prediction} at horizon F8 across 210 held-out C test windows using one shared \method{}-WM model (\%).}
\label{tab:c_embodiment_test}
\begin{tabular}{@{}lrrrrr@{}}
\toprule
Embodiment & $n$ & New F1$\uparrow$ & Obj.~IoU$\uparrow$ & Sem.~IoU$\uparrow$ & Ghost$\downarrow$\\
\midrule
ARX-X5 & 42 & \cbest{72.72} & 81.88 & 76.86 & \csec{3.07}\\
ALOHA AgileX & 54 & \csec{71.86} & \cbest{84.90} & \cbest{82.15} & 9.40\\
Franka Panda & 45 & 57.52 & \csec{82.79} & \csec{79.66} & 33.93\\
Piper & 33 & \ctrd{71.57} & 80.37 & 73.31 & \cbest{2.30}\\
UR5 + WSG & 36 & 57.11 & 70.92 & 67.47 & 16.23\\
\midrule
All embodiments & 210 & 66.47 & 81.45 & 77.63 & 13.49\\
\bottomrule
\end{tabular}
\end{table}

\begin{figure*}[!t]
\centering
\includegraphics[width=0.92\textwidth]{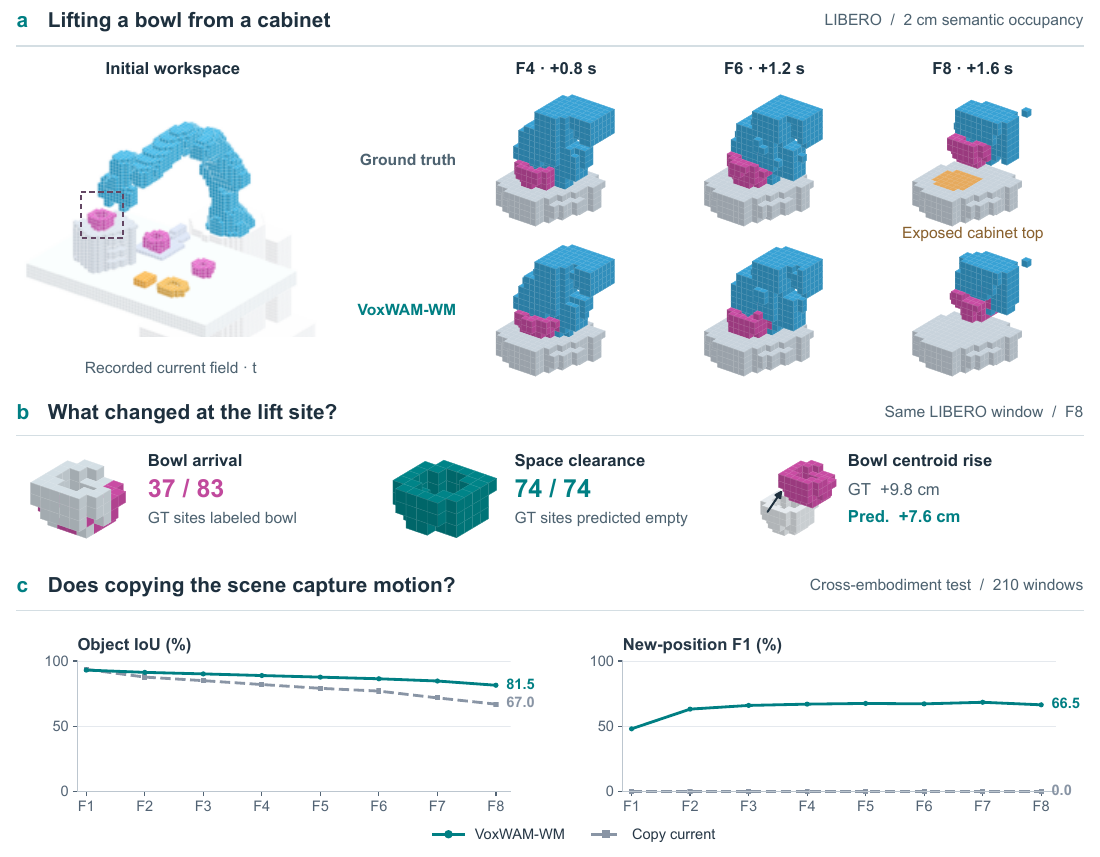}
\caption{\textbf{Bowl lift in a fixed workspace frame.} In the LIBERO example (a,b), the unified \method{}-WM labels $37/83$ newly bowl-occupied sites correctly and predicts empty space at all $74$ vacated sites that become fully empty. Gold marks existing cabinet material exposed by the lift. Height changes are measured from the predicted and recorded bowl centroids. Panel (c) reports pooled object metrics across horizons on all $210$ cross-embodiment test windows.}
\label{fig:supp_bowl_lift}
\end{figure*}

\begin{figure*}[!t]
\centering
\includegraphics[width=0.92\textwidth]{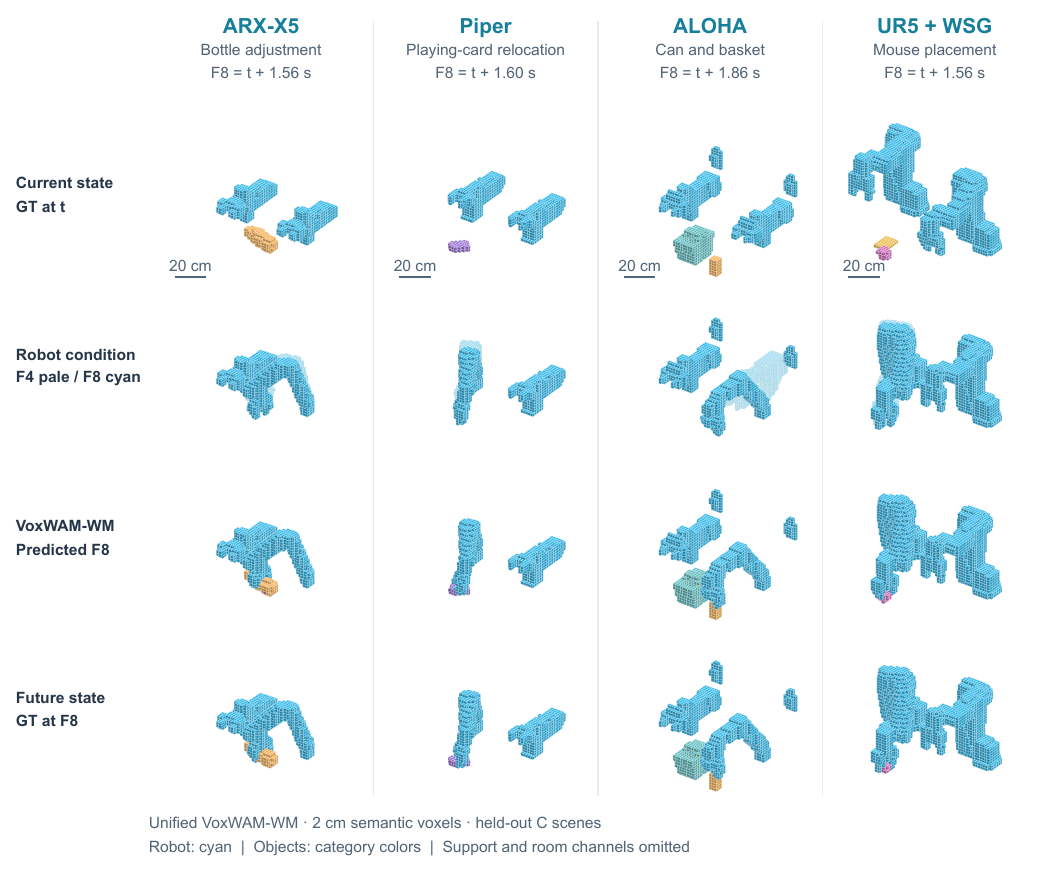}
\caption{\textbf{One unified world model across four robot embodiments.} Each column follows a held-out scene predicted by the same unified \method{}-WM model without kinematic retargeting. The second row overlays recorded eight-step robot-volume conditions (pale cyan: cells occupied at F4 only; saturated cyan: F8). The bottom rows compare the raw F8 prediction and ground truth at the indicated physical horizon. Quantitative results across all five embodiments are given in Table~\ref{tab:c_embodiment_test}.}
\label{fig:supp_robot_condition}
\end{figure*}

Figure~\ref{fig:supp_bowl_lift} follows one LIBERO interaction at fixed workspace coordinates. Across the 210 C-domain test windows, copying the current field still gives $93.64\%$ object IoU at F1 while detecting zero newly occupied object sites, whereas the unified \method{}-WM obtains $93.07\%$ object IoU and $48.08\%$ new-position F1 at the same horizon.
Figure~\ref{fig:supp_robot_condition} visualizes the recorded robot-volume conditions and raw scene predictions across four distinct robot embodiments.

\begin{figure*}[!t]
\centering
\includegraphics[width=0.88\textwidth]{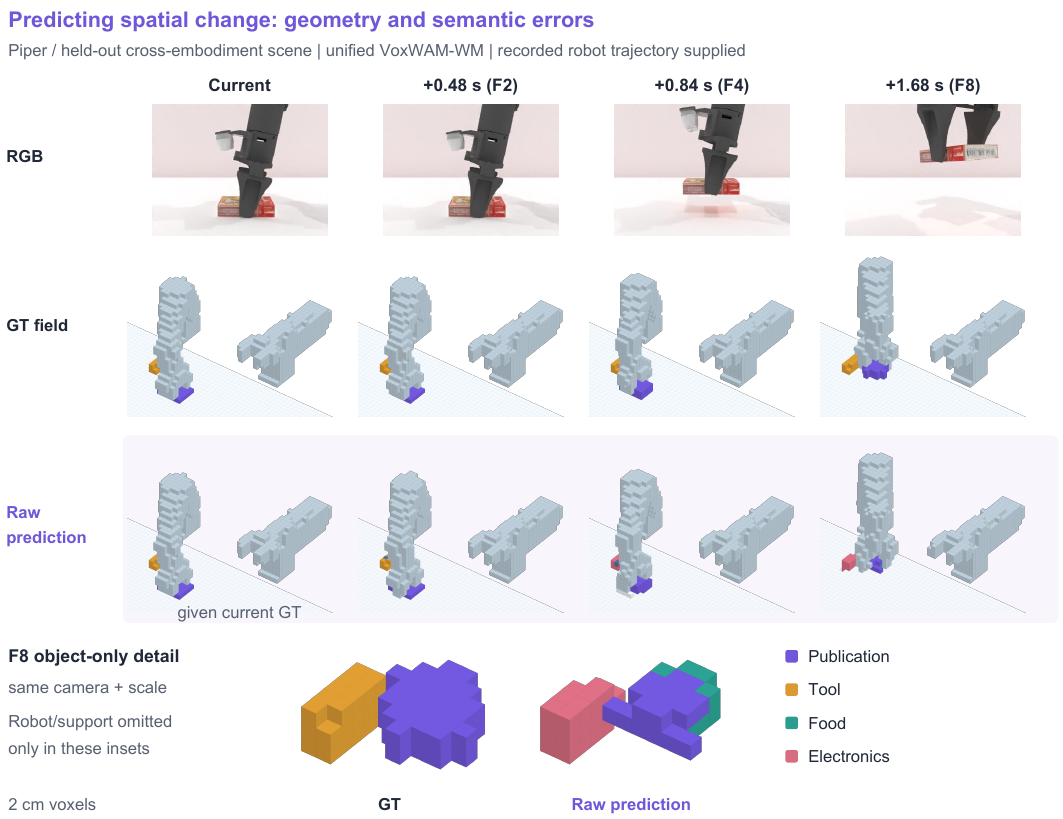}
\caption{\textbf{Multi-horizon 4D semantic occupancy generation ($F_2, F_4, F_8$) and semantic error inspection.} Raw \method{}-WM predictions on held-out cross-embodiment scene \texttt{C:place\_a2b\_left:piper} ($F_2=0.48\,\text{s}$, $F_4=0.84\,\text{s}$, $F_8=1.68\,\text{s}$) conditioned on current observations and swept robot-only volumes ($70.71\%$ New F1, $0.00\%$ Ghost at $F_8$). Object-only $F_8$ insets transparently expose remaining fine-grained category confusions on small clutter.}
\label{fig:supp_inference_world}
\end{figure*}

\paragraph{All-channel free-space clearance, semantic arrival, and structural revelation.}
Table~\ref{tab:world_selection} compares unified multi-domain training against domain-specialized adaptation on Domains~A and~B, and Table~\ref{tab:c_embodiment_test} breaks down the 210 held-out C test windows across all five trained robot morphologies (evaluating unified multi-morphology conditioning on novel scene layouts where all five embodiments occur on both sides of the split). Figure~\ref{fig:supp_inference_world} visualizes intermediate horizons ($F_2, F_4, F_8$) alongside fine-grained semantic failure modes.

Beyond the object-union ($c \in \{4,\dots,18\}$) New~F1, Sem.~IoU, Cls.~F1, and Ghost scores reported in main-text Table~3, evaluating the full $19$-channel occupancy union ($c \in \{0,\dots,18\}$, including \texttt{unknown}, \texttt{support}, \texttt{structure}, and \texttt{robot}) across all $520$ held-out windows confirms that \method{}-WM predicts genuine all-channel free space $0^{19}$ at vacated coordinates rather than relabeling residual occupancy into non-object channels: at horizon $F_8$, unified \method{}-WM achieves \textbf{96.16\%}, \textbf{97.80\%}, and \textbf{96.69\%} all-channel dynamic arrival New~F1 and \textbf{98.35\%} ($1.65\%$ all-channel ghost over $92{,}795$ vacated voxels), \textbf{99.64\%} ($0.36\%$ ghost over $247{,}563$ vacated voxels), and \textbf{98.78\%} ($1.22\%$ ghost over $213{,}770$ vacated voxels) true $19$-channel empty-space clearance on Domains~A, B, and~C, respectively (with $97.74\%$ [$822/841$] all-channel empty clearance specifically at vacated object sites and $65.32\%$ [$665/1{,}018$] per-class semantic recall on newly arrived object voxels across the $24$ full-grid diagnostic windows). Note that \emph{structural revelation} on $\mathcal{G}$ acts complementarily across perception and dynamics rather than hallucinating unobserved geometry during rollout: calibrated multi-view RGB-to-field lifting first reconstructs partially occluded objects and container cavities into the current 3D state (Fig.~\ref{fig:supp_perception_expanded}), after which 4D occupancy transitions clear overlying obstacles while preserving underlying support geometry (Fig.~\ref{fig:supp_bowl_lift}), explicitly exposing unobstructed contactable surfaces to the policy.

Across all $520$ distinct validation/test windows (A150, B160, C210; $830$ total model-window evaluations including specialized A/B models), terminal F8 displacement readouts (evaluated via a clean $s=0$ pass on the terminal Euler latent) substantially reduce endpoint error relative to the static \emph{Copy Current} reference (main-text Table~3; the unconditioned \emph{w/o Robot Vol.} baseline omits a displacement head and is marked `--`): on pooled $16\,\text{cm}$ training support, unified \method{}-WM achieves $0.242$, $0.299$, and $0.356\,\text{cm}$ per-window macro EPE vs.\ $3.852$, $5.896$, and $5.636\,\text{cm}$ static copy ($0.207$ and $0.236\,\text{cm}$ for domain-specialized A/B models); mapped back to $2\,\text{cm}$ moving-object source voxels with $>2\,\text{cm}$ ground-truth F8 motion, macro EPE reaches $3.080$, $5.148$, and $3.527\,\text{cm}$ ($3.316$, $4.904$, and $2.942\,\text{cm}$ micro EPE) vs.\ $9.73$, $17.80$, and $11.39\,\text{cm}$ static copy ($2.827$ and $4.924\,\text{cm}$ with domain specialization).

\clearpage
\subsection{World-model transfer and policy evaluation}
\label{app:plus}
\begin{figure*}[!t]
\centering
\includegraphics[width=0.92\textwidth]{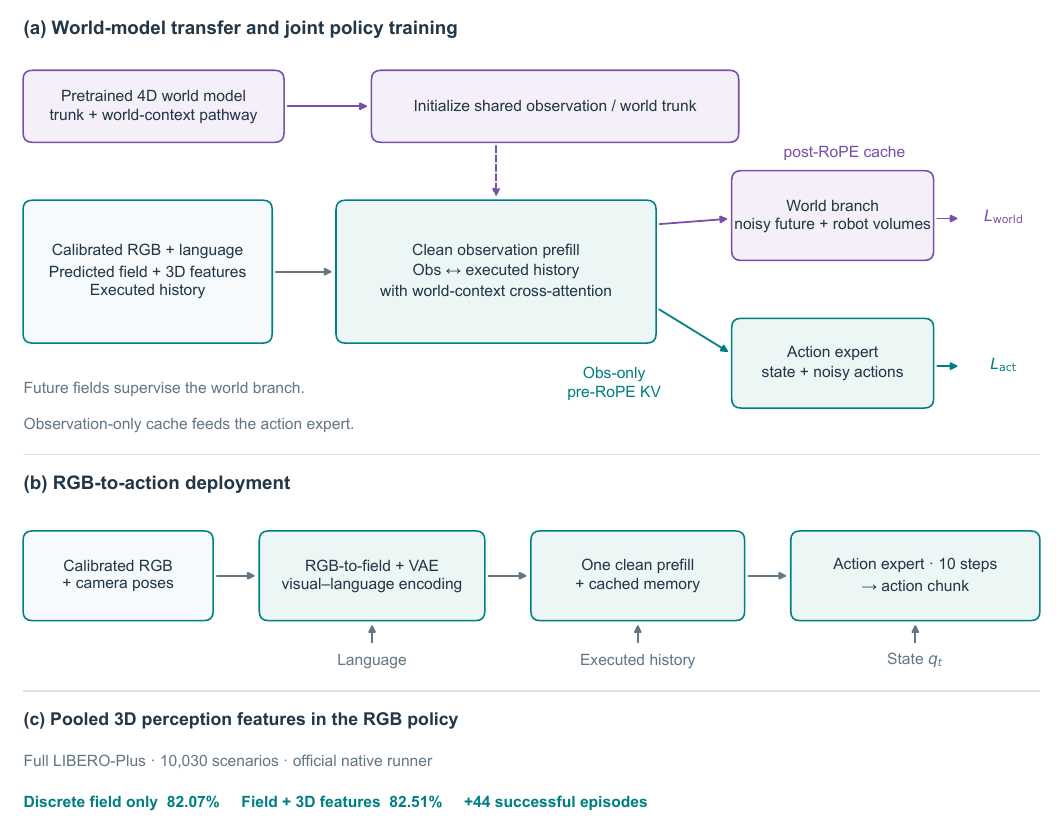}
\caption{\textbf{World-model transfer and RGB policy execution.} During joint training, the world branch reads future robot conditions. The action expert attends to the clean observation slots after they have mixed with executed history. At deployment the expert directly generates an action chunk. Panel (c) compares the discrete-field and pooled-feature policies under the same perception frontend across all $10{,}030$ LIBERO-Plus scenarios.}
\label{fig:supp_world_to_policy}
\end{figure*}

Figure~\ref{fig:supp_world_to_policy} shows how the clean observation memory connects the pretrained world trunk to action generation. At deployment the policy encodes the observations once and reuses their memory over the action denoising steps.

\begin{table*}[!t]
\centering
\footnotesize
\setlength{\tabcolsep}{3.8pt}
\caption{\textbf{Complete seven-axis LIBERO-Plus breakdowns} (\%, MuJoCo~3.3.2, zero execution errors). \emph{Panel A} provides all seven perturbation axes for the six policy-module ablations in main-text Table~4 ($1{,}506$ subset, corrected runner; official native runner reaches $83.53\% / 84.00\%$). \emph{Panel B} isolates zero-shot observation swaps under identical policy weights ($1{,}506$ subset; standard LIBERO $2{,}000$-trial averages in parentheses). \emph{Panel C} reports full $10{,}030$-scenario sensor-depth-free calibrated RGB evaluations under the official native runner.}
\label{tab:plus_groups}
\begin{tabular}{@{}lrrrrrrrr@{}}
\toprule
Policy / Observation Regime & BG & Cam & Lang & Light & Lay & Rob & Noise & All$\uparrow$\\
\midrule
\multicolumn{9}{@{}l}{\textit{A. Policy module decomposition ($1{,}506$ subset, complete seven-axis breakdown of main Table~4)}}\\
Single-stream (w/o WM, w/o $\mathcal{C}_t^{\mathrm{world}}$) & 83.2 & 71.2 & 86.5 & 87.7 & 76.4 & 45.5 & 77.0 & 75.30\\
Action-free WM, w/o $\mathcal{C}_t^{\mathrm{world}}$ (Post-RoPE) & 77.3 & 74.2 & \cbest{86.9} & \cbest{92.0} & 70.5 & 42.9 & 79.4 & 74.77\\
Rob.-WM, w/o $\mathcal{C}_t^{\mathrm{world}}$ (Post-RoPE) & \cbest{90.8} & 74.2 & \csec{85.3} & 90.7 & 80.0 & 47.0 & 81.7 & 78.35\\
Action-free WM + $\mathcal{C}_t^{\mathrm{world}}$ (Post-RoPE) & \csec{90.3} & 80.8 & 79.1 & \cbest{92.0} & 74.6 & 48.0 & 87.5 & 78.82\\
Rob.-WM + $\mathcal{C}_t^{\mathrm{world}}$ (Post-RoPE) & 77.8 & \csec{86.7} & 75.4 & 91.4 & \csec{80.5} & \csec{59.1} & \cbest{92.2} & \csec{80.68}\\
\textbf{Rob.-WM + $\mathcal{C}_t^{\mathrm{world}}$ + Pre-RoPE (Full)} & 78.4 & \cbest{90.0} & 77.5 & 91.4 & \cbest{80.9} & \cbest{60.1} & \csec{91.4} & \cbest{81.67}\\
\midrule
\multicolumn{9}{@{}l}{\textit{B. Zero-shot observation swaps under identical Pre-RoPE policy weights ($1{,}506$ subset)}}\\
Oracle GT field + sensor depth (LIBERO: $94.9\%$) & 77.3 & \cbest{85.4} & 75.8 & 87.7 & \cbest{82.3} & \cbest{58.6} & \cbest{90.3} & \cbest{79.95}\\
Zero-shot pred.\ field + sensor depth (LIBERO: $94.8\%$) & \cbest{78.9} & \csec{82.9} & \cbest{77.5} & \cbest{90.1} & \csec{80.0} & \csec{58.1} & \csec{89.9} & \csec{79.81}\\
Zero-shot pred.\ field + frozen DA3 geom.\ (LIBERO: $43.8\%$) & 40.0 & 32.9 & 36.5 & 48.8 & 35.9 & 25.8 & 32.3 & 35.46\\
\midrule
\multicolumn{9}{@{}l}{\textit{C. Calibrated RGB visual-bridge evaluations across all $10{,}030$ OOD scenarios (official native runner)}}\\
$-$ Prototype specialization ($\mathcal{L}_{\mathrm{proto}}$) & 75.2 & 82.0 & \cbest{79.8} & 88.6 & 77.2 & 65.6 & 85.8 & 79.01\\
$-$ Pooled 3D features ($F_t^{\mathrm{vol}}$, discrete field only) & \cbest{79.7} & \csec{84.4} & 79.2 & \csec{91.5} & \cbest{80.0} & \csec{69.7} & \csec{91.3} & \csec{82.07}\\
\textbf{\method{} (Full RGB, main Table~1 \& Table~5)} & \cbest{79.7} & \cbest{85.6} & \csec{79.6} & \cbest{92.7} & \csec{79.5} & \cbest{70.2} & \cbest{91.6} & \cbest{82.51}\\
\bottomrule
\end{tabular}
\end{table*}

\ifextendedresults
\begin{table*}[!t]
\centering
\footnotesize
\setlength{\tabcolsep}{3.8pt}
\caption{\textbf{Combined boundary-complete supervision and synchronized language recipe across all $10{,}030$ LIBERO-Plus OOD scenarios} (\%, MuJoCo~3.3.2, official native runner, calibrated RGB + frozen DA3 + prototype-specialized frontend + frozen 3D Occupancy VAE, zero execution errors). Unmasking terminal trajectory frames for action supervision via horizon validity masks, synchronizing Florence-2/UMT5 instruction rewrites, and continuing optimization jointly improve all seven perturbation axes within the identical $0.8\text{B}$ \method{} architecture.}
\label{tab:supp_boundary_diag}
\begin{tabular*}{\textwidth}{@{\extracolsep{\fill}}lrrrrrrrr r@{}}
\toprule
 & \multicolumn{8}{c}{Full LIBERO-Plus ($10{,}030$ OOD scenarios)} & \multicolumn{1}{c}{Sub.\ ($1{,}506$)}\\
\cmidrule(lr){2-9}\cmidrule(lr){10-10}
\method{} Supervision Recipe & BG & Cam. & Lang. & Light & Lay. & Rob. & Noise & Overall & All (Cam.)\\
\midrule
Window-coupled base (main Table~1) & 79.65 & 85.62 & 79.64 & 92.73 & 79.54 & 70.19 & 91.57 & 82.51 & 82.67 (86.7)\\
\textbf{+ Boundary-complete \& synced lang.} & \cbest{86.06} & \cbest{92.62} & \cbest{85.82} & \cbest{95.53} & \cbest{84.52} & \cbest{73.03} & \cbest{95.07} & \cbest{87.34} & \cbest{88.84} (\cbest{94.6})\\
\midrule
$\Delta$ (Boundary-complete vs.\ Base, pp) & \textbf{+6.41} & \textbf{+7.00} & \textbf{+6.18} & $+2.80$ & \textbf{+4.98} & $+2.84$ & $+3.50$ & \textbf{+4.83} & \textbf{+6.17} (\textbf{+7.9})\\
\bottomrule
\end{tabular*}
\end{table*}

\fi

\paragraph{How 3D semantic fields and 4D world pretraining drive closed-loop control.}
Synthesizing the controlled comparisons in Table~\ref{tab:plus_groups} directly addresses why view-invariant 3D semantic fields and action-conditioned 4D world pretraining improve manipulation despite bypassing future decoding at test time:
(i)~\emph{3D field representation vs.\ 2D patch geometry:} under identical camera extrinsics, omitting 3D world context leaves Camera Viewpoints at $71.2\%$ (Panel~A), and zero-shot swapping unadapted DA3 2D patch geometry drops accuracy to $35.46\%$ whereas predicted discrete $2\,\text{cm}$ 3D fields match ground-truth fields within $0.14\,\text{pp}$ ($79.81\%$ vs.\ $79.95\%$, Panel~B); co-adapting on prototype-aligned 3D fields and pooled $2\,\text{cm}$ features lifts full-split Camera robustness to $85.62\%$ (and $92.62\%$ in Table~\ref{tab:supp_boundary_diag}) without external robot corpora; and
(ii)~\emph{4D action-conditioned world pretraining:} under an identical single-prefill test-time inference path (Panel~A), action-free 4D world pretraining leaves \texttt{RobotInitialStates} at $48.0\%$ (vs.\ $45.5\%$ without world pretraining), whereas robot-volume-conditioned \method{}-WM pretraining paired with $\mathcal{C}_t^{\mathrm{world}}$ and Pre-RoPE routing boosts \texttt{RobotInitialStates} by $+12.1\,\text{pp}$ ($60.1\%$) and Camera Viewpoints to $90.0\%$, confirming that swept-volume 4D co-training embeds physical contact and clearance priors directly into the shared clean observation memory.

\paragraph{Detailed breakdown of policy ablations, zero-shot swaps, and visual-bridge co-adaptation.}
Table~\ref{tab:plus_groups} provides the complete seven-axis LIBERO-Plus breakdowns directly supporting main-text Tables~1, 4, and~5:
\begin{itemize}
    \item \textbf{Policy module decomposition (Panel~A):} Across all seven perturbation categories on the $1{,}506$ subset, combining robot-volume-conditioned \method{}-WM pretraining, multimodal world-context cross-attention ($\mathcal{C}_t^{\mathrm{world}}$), and pre-RoPE observation K/V routing achieves the strongest overall ($81.67\%$) and Camera Viewpoints ($90.0\%$) robustness. Replacing pre-RoPE with post-RoPE lowers Camera accuracy to $86.7\%$ ($80.68\%$ overall), substituting action-free world pretraining drops Robot Initial States by $-11.1\,\text{pp}$ ($48.0\%$), and removing $\mathcal{C}_t^{\mathrm{world}}$ reduces Camera accuracy to $74.2\%$ ($78.35\%$ overall; $74.77\%$--$75.30\%$ without both). Note that our corrected runner re-applies perturbed 7-DoF arm joint states after \texttt{set\_init\_state}, producing identical outcomes to the upstream official native runner on all $1{,}308$ non-robot scenarios while isolating the $198$ \texttt{RobotInitialStates} trials (where the official native runner reaches $83.53\%$ / $84.00\%$).
    \item \textbf{Single-factor zero-shot observation swaps (Panel~B):} Holding the Pre-RoPE policy weights strictly fixed, replacing ground-truth occupancy ($94.9\%$ standard LIBERO, $79.95\%$ subset) with zero-shot predicted occupancy while retaining measured depth preserves $94.8\%$ on standard LIBERO and $79.81\%$ on the subset, demonstrating negligible loss from discrete 3D field prediction alone. Conversely, replacing visual patch geometry zero-shot with frozen DA3 drops accuracy to $43.8\%$ on LIBERO and $35.46\%$ on the subset ($32.9\%$ Camera), localizing the zero-shot gap to unadapted 2D patch-geometry shift.
    \item \textbf{Calibrated RGB visual-bridge co-adaptation (Panel~C):} End-to-end visual-bridge co-adaptation eliminates this patch-geometry shift without hardware depth sensors. Across all $10{,}030$ LIBERO-Plus scenarios, prototype-specialized perception raises full-split accuracy from $79.01\%$ to $82.07\%$ (discrete field only), and coupling pooled $2\,\text{cm}$ volumetric features ($F_t^{\mathrm{vol}}$) via zero-initialized $\Phi_{\mathrm{vol}}$ further improves Camera Viewpoints ($84.4\%$ to \textbf{85.62\%}) and Lighting ($91.5\%$ to \textbf{92.73\%}), reaching \textbf{82.51\%} overall ($98.65\%$ on standard LIBERO in main-text Table~1).
\end{itemize}

\ifextendedresults
\paragraph{Combined boundary-complete supervision and synchronized instruction recipe.}
In the base window-coupled training pipeline, requiring eight valid future world targets excluded the final $32$ frames of each demonstration as current policy anchors---an interval containing the final gripper release in $35$ of $49$ demonstrations for multi-stage tasks such as \texttt{open\_top\_drawer\_and\_put\_bowl}. Decoupling policy anchor sampling from complete future windows---retaining the final $32$ trajectory frames ($15\%$ per-task anchor sampling) with valid $H=20$ action supervision while masking out-of-range future world targets in $\mathcal{L}_{\mathrm{world}}$---synchronizing sampled instruction rewrites across Florence-2 and UMT5, and continuing optimization jointly resolve this supervision gap within the identical $0.8\text{B}$ \method{} architecture, frozen perception frontend, and $1{,}960$ LIBERO demonstrations.
As shown in Table~\ref{tab:supp_boundary_diag}, this combined recipe improvement lifts full $10{,}030$-scenario LIBERO-Plus accuracy by \textbf{+4.83\,pp} from $82.51\%$ to \textbf{87.34\%} ($8{,}760/10{,}030$, zero execution errors; \textbf{88.84\%} on the $1{,}506$ subset), advancing every perturbation axis and pushing \textbf{Camera Viewpoints} by \textbf{+7.00\,pp} to \textbf{92.62\%} ($1{,}481/1{,}599$; \textbf{94.6\%} on subset Camera); note that because terminal-anchor unmasking, caption synchronization, and continued updates are applied together, this gain reflects their joint effect rather than a single isolated factor.
\fi

\subsection{RoboTwin~2.0 bimanual protocol and execution results}
\label{app:quick100}

\begin{figure*}[!t]
\centering
\includegraphics[width=0.96\textwidth]{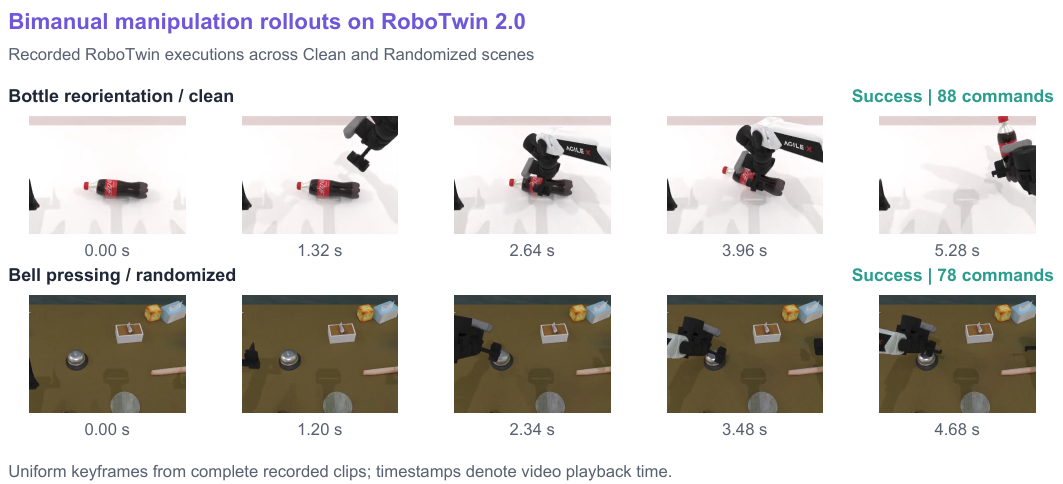}
\caption{\textbf{Recorded bimanual manipulation executions on RoboTwin~2.0.} Five uniform-progress keyframes per episode illustrating bottle uprighting on the Clean split ($88$ executed commands) and bell pressing on the domain-Randomized split ($78$ executed commands).}
\label{fig:policy_rollouts}
\end{figure*}

\begin{table}[t]
\centering
\footnotesize
\setlength{\tabcolsep}{2.8pt}
\caption{\textbf{RoboTwin~2.0 bimanual manipulation success} (\%) across all 50 tasks on unseen Clean and domain-Randomized test splits under calibrated multi-view RGB control without hardware depth sensors.}
\label{tab:quick100}
\begin{tabular}{@{}llrr@{}}
\toprule
Evaluation Split & Perturbation Scope & Tasks & SR (\%)\\
\midrule
Clean (\texttt{demo\_clean}) & Unseen object poses & 50 & \textbf{92.8}\\
Randomized (\texttt{demo\_rand.}) & Tex., light, clutter, pose & 50 & \textbf{92.3}\\
\midrule
Mean across splits & Clean + Randomized & 50 & \textbf{92.55}\\
\bottomrule
\end{tabular}
\end{table}

Following the standard multi-task bimanual protocol on RoboTwin~2.0~\cite{robotwin,fasterwam,imagewam,flexpi}, policies are trained jointly on $50$ clean and $500$ domain-randomized demonstrations per task across all $50$ manipulation tasks ($27{,}500$ demonstrations total) from synchronized multi-view calibrated RGB observations (overhead/front and dual wrist cameras), language instructions, and bimanual proprioception. At deployment, \method{} executes closed-loop bimanual control purely from calibrated multi-view RGB without hardware depth sensors ($10$-step Euler action flow, replan horizon $28$), and is evaluated separately on unseen \emph{Clean} (\texttt{demo\_clean}) and domain-\emph{Randomized} (\texttt{demo\_randomized}: randomized table/background textures, lighting, distractors, and object placements) splits using native task success predicates. As summarized in Table~\ref{tab:quick100} (and main-text Table~1), \method{} achieves \textbf{92.8\%} on Clean and \textbf{92.3\%} on Randomized splits (\textbf{92.55\%} average across splits), with representative bimanual rollouts shown in Fig.~\ref{fig:policy_rollouts}, matching $5\text{B}$--$6\text{B}$ video and pointmap WAMs~\cite{fasterwam,lingbotva,four_d_wam} with a compact generative DiT core.

\subsection{Metric definitions and aggregation}
\label{app:metrics}
\paragraph{Semantic fields and current-state estimation.}
Category zero denotes occupied geometry with an unresolved semantic type; an all-zero vector denotes empty space. Semantic micro-IoU pools category-specific intersections and unions over physical object categories 4--18. FP/GT divides false-positive semantic voxels by GT semantic support. Small-entity recall pools matching-category GT coverage over 203 entities ($\le\!128$ voxels); zero-hit counts entities with zero matching-category voxels. Manipulation-target recall averages per-entity recall equally across bound target instances.

\paragraph{Temporal reconstruction, future 4D occupancy, and 3D displacement.}
Moving-small recall restricts entity-frame observations to dynamic, visible objects in categories 4--18 ($\le\!128$ voxels; 301/576/466 entity-frames in A/B/C) averaged equally. For future prediction at horizon $k$ (reported at final horizon F8), let $C$ be the current GT object union (categories 4--18), $G_k$ the future GT union, and $P_k$ the predicted future union. Object IoU scores $P_k$ vs.\ $G_k$; New-position F1 compares $P_k\setminus C$ against $G_k\setminus C$; with vacated support $V_k=C\setminus G_k$, object-union Ghost is $|P_k\cap V_k|/|V_k|$ after pooling counts across windows, while all-channel free-space clearance ($1 - \mathrm{Ghost}_{\mathrm{all}}$ in Sec.~\ref{app:world_selection}) evaluates the identical vacated-site test over the full $19$-channel union $c \in \{0,\dots,18\}$ to verify true $0^{19}$ empty predictions. \emph{Sem.~IoU} pools category-specific TP/FP/FN across object classes 4--18 at F8, while \emph{Cls.~F1} averages class-wise F1 over active object categories with nonzero GT support. Physical displacement EPE evaluates L2 endpoint error (cm) between terminal F8 predicted displacements ($16\,\text{cm}$ sites mapped to $2\,\text{cm}$ source voxels) and ground-truth 3D material correspondences on object voxels (classes 4--18) exhibiting $>2\,\text{cm}$ F8 motion, averaged across windows with active moving objects.

\subsection{Deployment parameters and runtime}
\label{app:deployment}
Table~\ref{tab:parameters} and Table~\ref{tab:supp_provenance} account for every unique resident parameter in both the latency-profiled single-stream configuration ($171.74\text{M}$ DiT core, $758.97\text{M}$ policy, $1{,}238.06\text{M}$ full resident RGB-to-action stack) and the full-context \method{} flagship ($213.67\text{M}$ DiT core retaining $41.93\text{M}$ world-context/cross-attention parameters, plus $0.30\text{M}$ for the $384\!\rightarrow\!768$ $\Phi_{\mathrm{vol}}$ adapter, totaling $801.21\text{M}$ policy and $1{,}280.30\text{M}$ full resident stack; only the $57.45\text{M}$ encoder of the $140.63\text{M}$ VAE executes on the control path).

\begin{table*}[!t]
\begin{minipage}[t]{\columnwidth}
\centering
\small
\setlength{\tabcolsep}{2.6pt}
\caption{\textbf{Resident RGB-to-action parameters.} Counts include all loaded components once for the latency-profiled single-stream stack ($1{,}238.06\text{M}$) alongside the full-context \method{} flagship ($1{,}280.30\text{M}$, adding $41.93\text{M}$ world-context/cross-attention and $0.30\text{M}$ $\Phi_{\mathrm{vol}}$; see Table~\ref{tab:supp_provenance}). Only the $57.45\text{M}$ encoder of the $140.63\text{M}$ VAE executes on the control path.}
\label{tab:parameters}
\begin{tabular}{@{}lrr@{}}
\toprule
Resident component & Profiled (M) & Flagship (M)\\
\midrule
World--action policy & 758.97 & 801.21\\
DA3 depth estimator & 334.17 & 334.17\\
RGB-to-occupancy frontend & 2.44 & 2.44\\
Full 3D Occupancy VAE & 140.63 & 140.63\\
External frozen history encoder & 1.85 & 1.85\\
\midrule
Unique resident total & 1,238.06 & 1,280.30\\
\bottomrule
\end{tabular}
\end{minipage}\hfill
\begin{minipage}[t]{\columnwidth}
\centering
\small
\setlength{\tabcolsep}{3.6pt}
\caption{\textbf{Baseline RGB-to-action latency} (ms) on one RTX~5090~D~v2, batch one, FP32 weights and BF16 inference without compilation. Total: 50 calls after ten warmups. Stages: ten additional synchronized calls. Inputs use predicted occupancy and depth.}
\label{tab:efficiency}
\begin{tabular}{@{}lrrr@{}}
\toprule
Stage & Mean & P50 & P95\\
\midrule
DA3 + RGB preprocessing & 61.438 & 61.259 & 62.944\\
Input transfer + assembly & 1.412 & 1.439 & 1.521\\
RGB-to-occupancy & 17.247 & 17.373 & 17.786\\
Threshold + robot extraction & 0.071 & 0.070 & 0.077\\
VAE (scene + robot) & 40.338 & 40.335 & 40.363\\
History encoding & 1.019 & 1.008 & 1.079\\
Florence + visual geometry & 16.876 & 16.905 & 17.123\\
Observation prefill & 13.153 & 13.129 & 13.493\\
Ten-step action DiT & 95.625 & 95.796 & 96.779\\
Output transfer + OSC decode & 0.556 & 0.554 & 0.586\\
\midrule
End-to-end total & 249.870 & 249.199 & 254.240\\
\bottomrule
\end{tabular}
\end{minipage}
\end{table*}

Single-GPU runtime profiling (Table~\ref{tab:efficiency}) measures the $1{,}238.06\text{M}$ single-stream RGB-to-action stack on one NVIDIA RTX~5090~D~v2 at batch size one (FP32 resident parameters, BF16 autocast, PyTorch~2.7.1, CUDA~12.8) from two decoded $512^2$ RGB views, calibration, current robot state, and executed history to decoded OSC commands, with zero latent or DA3 caching. Across 50 uninterrupted calls after ten warmups, eager execution yields P50/P95 of $249.20/254.24\,\text{ms}$ ($5.387/5.773\,\text{GiB}$ allocated/reserved VRAM). Eliminating host--device sync stalls and applying \texttt{torch.compile} plus three-bucket CUDA Graphs accelerates the $10$-step action expert ($53.32\text{M}$, identical in width and depth across single-stream and full-context variants) by $3.36\times$ ($100.18\!\rightarrow\!29.83\,\text{ms}$) and cuts end-to-end P50/P95 from $253.71/256.92\,\text{ms}$ to \textbf{183.98/185.39\,ms} within $\mathrm{atol}=0.005$, $\mathrm{rtol}=0.01$; these timings apply to the profiled single-stream model. The full-context policy also runs world-context cross-attention and the $\Phi_{\mathrm{vol}}$ projection during prefill.

\subsection{Limitations and future work}
\label{app:limitations}
First, while the fixed $2\,\text{cm}$ semantic lattice represents empty space everywhere on $\mathcal{G}$, RGB-to-field perception observes partial camera views without an explicit occlusion-uncertainty channel; distinguishing confirmed free space from unobservable shadow regions is an important safety step for cluttered physical cells.
Second, our auxiliary 3D displacement head predicts source-support average motion at $16\,\text{cm}$ latent sites ($r=8$), which captures macro object transport ($2.83$--$5.15\,\text{cm}$ EPE) rather than sub-centimeter finger--object slip, and offline 4D world evaluations condition on recorded future robot volumes rather than closed-loop forward-kinematics rollouts during test-time model-predictive search.
Third, our five-embodiment world evaluation tests unified conditioning across five morphologies seen during pretraining on novel scene layouts rather than zero-shot transfer to unseen robot kinematics.
Future work will explore uncertainty-aware adaptive-resolution fields, online FK-conditioned planning, and real-world single- and bimanual robot deployments.

\end{document}